\pdfoutput=1
\RequirePackage{fix-cm}

\documentclass{article}

\usepackage[T1]{fontenc}
\usepackage{microtype}
\usepackage{graphicx}
\usepackage{subcaption}
\usepackage{booktabs} 
\usepackage{multirow}

\usepackage{hyperref}

\usepackage[preprint]{icml2027}

\usepackage[scale=0.94]{tgheros}
\usepackage[scaled=0.93]{inconsolata}
\usepackage[skins]{tcolorbox}
\usepackage{fontawesome5}

\usepackage{amsmath}
\usepackage{amssymb}
\usepackage{mathtools}
\usepackage{amsthm}

\usepackage[capitalize,noabbrev]{cleveref}

\definecolor{pkuCrimson}{HTML}{8C1515}
\definecolor{pkuLink}{HTML}{9D3838}
\definecolor{pkuCardBg}{HTML}{F8F1F1}
\definecolor{pkuCardBorder}{HTML}{C99090}
\definecolor{pkuRuleLight}{HTML}{DFBFBF}
\definecolor{pkuSlate}{HTML}{111827}
\definecolor{pkuBody}{HTML}{1F2937}

\makeatletter
\def\section{\@startsection{section}{1}{\z@}{-0.12in}{0.02in}
  {\large\sffamily\bfseries\color{pkuCrimson}\raggedright}}
\def\subsection{\@startsection{subsection}{2}{\z@}{-0.10in}{0.01in}
  {\normalsize\sffamily\bfseries\color{pkuSlate}\raggedright}}
\makeatother

\hypersetup{
  pdftitle={ProxyEditor: Learning Task-Agnostic Video Editing via Edit-Local Executable 3D Proxies},
  pdfauthor={Yuanhong Zheng, Boyang Xia, Rui Wang, Ruichuan An, Jungang Li, Shujie Li, Yifan Zhang, Siyi Qian, Yuanxing Zhang, Wentao Zhang},
  pdfsubject={Preprint},
  urlcolor=pkuLink,
}

\theoremstyle{plain}

\theoremstyle{definition}

\theoremstyle{remark}

\icmltitlerunning{ProxyEditor: Video Editing via Edit-Local 3D Proxies}

\begin{document}

\makeatletter
\global\icml@noticeprintedtrue
\makeatother

\icmlkeywords{Video Editing, Executable 3D Proxies, Code-to-Video, Flow Matching, Zero-Shot Generalization}

\twocolumn[{%
  \vspace*{-0.46in}
  \noindent
  \begin{minipage}{\textwidth}
    \noindent
    $\vcenter{\hbox{\includegraphics[height=0.42in]{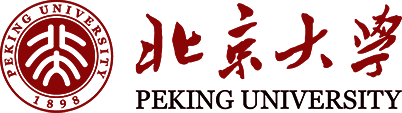}}}$%
    \hspace{2.2em}%
    $\vcenter{\hbox{\includegraphics[height=0.39in]{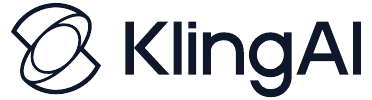}}}$\par
    \vspace{5.0pt}
    {\color{pkuCrimson}\hrule height 1.8pt}
  \end{minipage}

  \vspace{11pt}

  {\centering\sffamily\bfseries\fontsize{15.8}{20.2}\selectfont\color{pkuSlate}%
    \raisebox{-0.18em}{\includegraphics[height=1.18em]{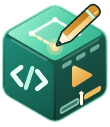}}\hspace{0.28em}%
    ProxyEditor: Learning Task-Agnostic Video Editing via\\
    Edit-Local Executable 3D Proxies\par}

  \vspace{9.5pt}
  {\color{pkuRuleLight}\hrule height 0.65pt}
  \vspace{8.5pt}

  {\centering\sffamily
    {\bfseries\fontsize{10.4}{14.2}\selectfont\color{pkuSlate}%
      Yuanhong Zheng\textsuperscript{1,2,*}\hspace{1.25em}Boyang Xia\textsuperscript{2,*,\(\spadesuit\)}\hspace{1.25em}Rui Wang\textsuperscript{2,*}\hspace{1.25em}Ruichuan An\textsuperscript{1}\hspace{1.25em}Jungang Li\textsuperscript{3}\\
      Shujie Li\textsuperscript{2,4}\hspace{1.25em}Yifan Zhang\textsuperscript{5}\hspace{1.25em}Siyi Qian\textsuperscript{1}\hspace{1.25em}Yuanxing Zhang\textsuperscript{2,\(\spadesuit\)}\hspace{1.25em}Wentao Zhang\textsuperscript{1,\(\dagger\)}}\par
    \vspace{4.0pt}
    {\fontsize{9.3}{11.8}\selectfont\color{pkuBody}\textsuperscript{1}PKU\hspace{1.5em}\textsuperscript{2}Kling AI Research\hspace{1.5em}\textsuperscript{3}HKUST (GZ)\hspace{1.5em}\textsuperscript{4}HKU\hspace{1.5em}\textsuperscript{5}CASIA}\par
    \vspace{2.5pt}
    {\rmfamily\fontsize{8.4}{10.5}\selectfont\color{pkuBody}\textsuperscript{*}Equal Contribution\hspace{1.3em}\textsuperscript{\(\spadesuit\)}Project Lead\hspace{1.3em}\textsuperscript{\(\dagger\)}Corresponding Author}\par}

  \vspace{11pt}

  \begin{tcolorbox}[
    enhanced,
    width=\textwidth,
    colback=pkuCardBg,
    colframe=pkuCardBorder,
    boxrule=0.6pt,
    arc=6.5pt,
    left=16pt,
    right=16pt,
    top=11pt,
    bottom=11pt,
    boxsep=0pt,
    before skip=0pt,
    after skip=0pt,
  ]
    {\centering\sffamily\bfseries\fontsize{10.8}{13.0}\selectfont\color{pkuCrimson}Abstract\par}
    \vspace{5.5pt}

    {%
      \renewenvironment{abstract}{%
        \par\noindent\rmfamily\fontsize{9.5}{12.2}\selectfont\color{pkuBody}\ignorespaces
      }{\par}%
      \begin{abstract}
While modern video editors reliably handle conventional spatial and appearance edits, even frontier closed-source systems struggle on harder tasks requiring temporal choreography, causal reasoning, or reference-guided structural transfer.
End-to-end editors entangle spatio-temporal planning with pixel synthesis, making it difficult to coordinate multi-step motion, physical interactions, and 3D structural changes directly in pixel space.
We present \textbf{ProxyEditor}, which decouples planning from rendering via \emph{executable 3D visual proxies}: a multimodal coding agent plans timing, motion trajectories, physical contacts, and target geometry in explicit 3D code, rendering a proxy video that conditions a pretrained video generator for photorealistic, source-consistent synthesis.
Because video editing is inherently grounded in a source video, full 3D scene reconstruction is redundant and cost-prohibitive, and we instead model only the \emph{edit-local structural delta}.
We therefore design a structured \emph{Edit-Local Proxy Compiler} via a plan-compile-verify-patch pipeline that cuts proxy cost by over $20\times$ relative to full-scene reconstruction, paired with a video generator adapted for structural rendering.
Trained solely on temporal corpus ProxyTemp-5K, ProxyEditor improves open-weight INT8 MiniMax-H3 on OmniEdit-Bench by 27.2\% overall, 93.2\% on Temporal, and zero-shot by 45.8\% on Reasoning and 25.1\% on Reference, surpassing commercial editors including MiniMax-H3 (Proprietary), Wan 3.0, and Seedance 2.5.
It further generalizes zero-shot, achieving state-of-the-art performance on the physical benchmark PhyCoVE and competitive results against leading closed-source models on CoVEBench.
Rather than scaling paired editing data for every task, our results point to a modular paradigm where lightweight edit-local 3D programs handle open-world planning and a video generator learns source-grounded structural rendering once.
\end{abstract}
    }

    \vspace{8.0pt}

    {\noindent\fontsize{8.6}{11.4}\selectfont
      \renewcommand{\arraystretch}{1.18}%
      \begin{tabular}{@{}c@{\hspace{5.5pt}}l@{\hspace{6.0pt}}l@{}}
        {\color{pkuCrimson}\faGlobe} &
          {\sffamily\bfseries\color{pkuSlate}Project Page:} &
          \href{https://yuanhong-zheng.github.io/proxyeditor/}{\ttfamily\color{pkuLink}yuanhong-zheng.github.io/proxyeditor} \\
        \raisebox{-0.18em}{\includegraphics[height=1.05em]{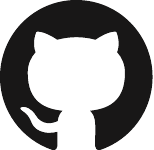}} &
          {\sffamily\bfseries\color{pkuSlate}GitHub Repo:} &
          \href{https://github.com/Yuanhong-Zheng/proxyeditor}{\ttfamily\color{pkuLink}github.com/Yuanhong-Zheng/proxyeditor} \\
        \raisebox{-0.18em}{\includegraphics[height=1.05em]{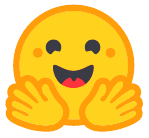}} &
          {\sffamily\bfseries\color{pkuSlate}Model:} &
          \href{https://huggingface.co/zyh200727/ProxyEditor}{\ttfamily\color{pkuLink}huggingface.co/zyh200727/ProxyEditor} \\
      \end{tabular}\par}
  \end{tcolorbox}
  \vspace{14pt}
}]
\thispagestyle{plain}

\section{Introduction}
\label{sec:intro}

\begin{figure*}[t]
  \centering
  \includegraphics[width=\textwidth]{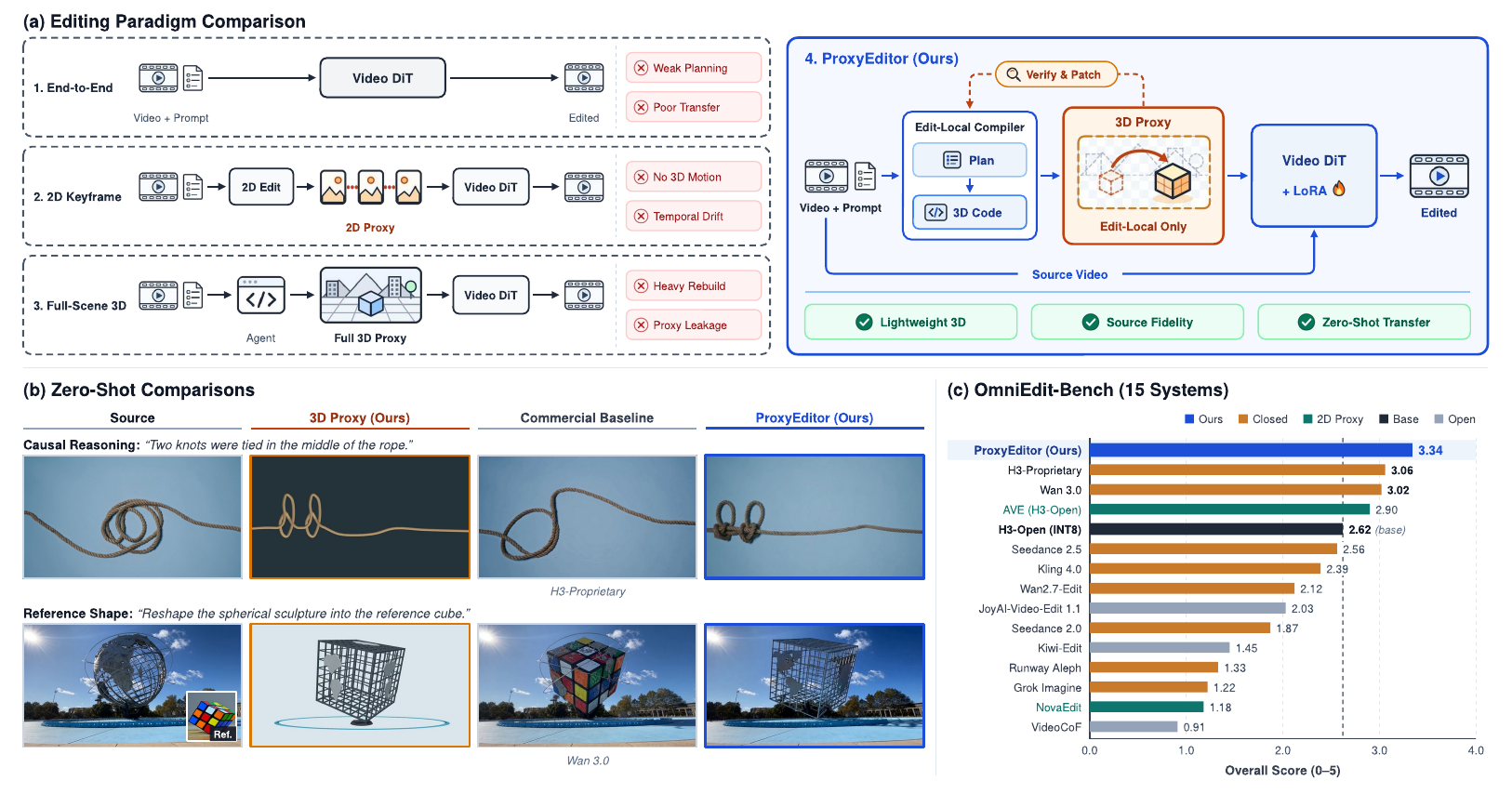}
  \caption{\textbf{Decoupling planning from rendering via edit-local 3D proxies unlocks zero-shot video editing.}
  (a) Paradigm comparison: ProxyEditor compiles only the edit-local 3D structural delta $\Delta S$ while preserving unchanged appearance from the source video.
  (b) Zero-shot OmniEdit-Bench examples where frontier commercial editors fail on causal knot topology or leak reference textures, whereas ProxyEditor succeeds.
  (c) Trained solely on temporal ProxyTemp-5K, ProxyEditor lifts open-weight H3-Open (2.62) to rank first across 15 systems (3.34), with gains on all four tracks (Table~\ref{tab:main}).}
  \label{fig:teaser}
\end{figure*}

Recent diffusion and flow-matching video foundation models reliably handle general synthesis as well as conventional spatial and appearance edits \citep{wan2025wan,bytedance2025seedance1,minimax2026h3}.
However, even frontier closed-source editors struggle on harder tasks requiring temporal choreography, causal reasoning, or reference-guided structural transfer: delaying an action or governing gradual state changes, pulling a coiled rope taut into two knots, or reshaping a spherical steel landmark into a reference-matched cube while retaining its metallic lattice and continent details (Figures~\ref{fig:teaser} and~\ref{fig:qualitative}).
These tasks demand coordinated changes in 3D geometry, timing, motion trajectories, and physical causality while remaining faithful to the unchanged appearance, lighting, and identity of the source footage.

Dominant instruction-guided video editors treat editing as a monolithic text-to-pixels mapping.
They either manipulate pretrained attention and probability flows without training \citep{geyer2024tokenflow,kulikov2025flowedit} or scale supervised fine-tuning to millions of paired videos \citep{jiang2025vace,wu2025insvie,zi2025senorita,he2025openve,bai2026ditto}.
The core bottleneck is task entanglement: pixel-level supervision forces one video generator to learn both open-world spatio-temporal planning and photorealistic synthesis from paired clips, causing fine-tuning to memorize in-domain shortcuts that transfer poorly to unseen editing tasks.
An alternative decoupled paradigm leverages 2D keyframe proxies \citep{ku2024anyv2v,pan2026nova,wang2026ave}, modifying sparse keyframes with a frontier image editor before video interpolation. However, discrete 2D pixel anchors fail to encode continuous 3D trajectories, occlusions, or physical causality and introduce cross-frame appearance drift.
Inspired by recent code-to-video generation pipelines \citep{liang2026codevideomodel,li2026videococo,fang2026coder,wang2026videocoder}, a natural paradigm is to decouple planning from rendering by invoking a multimodal coding agent to synthesize a 3D visual proxy that conditions the video generator.
However, realizing this paradigm for video editing faces two key obstacles.
First, reconstructing full 3D scenes with an unconstrained coding agent is highly redundant for source-grounded editing, incurring prohibitive synthesis costs exceeding video generation itself while diverting planning capacity toward unchanged scene regions \citep{hou2026worlddraft}.
Second, pretrained video generators are not natively trained to interpret abstract, flat-shaded 3D proxies, so training-free conditioning fails to map proxy geometry reliably into photorealistic, source-consistent pixels.

Unlike text-to-video generation, source-grounded video editing starts from an observed real video.
The source footage already supplies unchanged appearance, texture, and identity.
An executable visual proxy therefore needs to specify only the \emph{edit-local structural delta}, covering active actors, timing, motion trajectories, geometric contacts, and edit-relevant visual cues required by the instruction.
Isolating planning inside this minimal 3D proxy removes the burden of inferring physical causality or complex choreography directly from text in pixel space.
Adapting the video generator on proxy-conditioned pairs then teaches a \emph{task-agnostic structural renderer}: conditioned jointly on the source video and any edit-local 3D proxy, the generator follows the proxy to realize the requested structural changes while preserving unchanged regions to synthesize photorealistic video.

We introduce \textbf{ProxyEditor}, a factorized video editing framework built on edit-local executable 3D proxies (Section~\ref{sec:method}).
First, to avoid costly full-scene modeling, we design an \emph{Edit-Local Proxy Compiler} organized as a structured plan-compile-verify-patch pipeline.
Given a source video, an editing instruction, and optional reference media, a multimodal coding agent emits a compact JSON edit plan and compiles a minimal Three.js program over a neutral backdrop using reusable articulated primitives and scope auditing.
The compiler renders a deterministic proxy video and refines geometric errors through paired-frame visual checks and exact code patches.
Compared to unconstrained full-scene reconstruction, this structured compiler cuts proxy synthesis cost by over $20\times$ (Figure~\ref{fig:pareto}a), enabling both large-scale dataset curation and efficient test-time editing.
Second, we adapt an open-weight INT8 MiniMax-H3 video generator with a low-rank adapter \citep{hu2022lora} on paired source, proxy, and target clips to reliably follow the 3D proxy while preserving unchanged source content.

ProxyEditor differs cleanly from four neighboring lines of work.
Large-scale instruction-tuned editors \citep{jiang2025vace,wu2025insvie,zi2025senorita,bai2026ditto} scale paired supervision to millions of clips while keeping planning entangled in pixel weights, whereas ProxyEditor trains on ProxyTemp-5K (5,352 single-track temporal edits) and offloads planning to executable 3D code.
2D keyframe-proxy editors \citep{ku2024anyv2v,pan2026nova,wang2026ave} rely on sparse edited images as pixel anchors, limiting continuous physical reasoning and cross-frame consistency. ProxyEditor instead expresses structural plans as continuous edit-local 3D proxy videos.
Prior 3D- and physics-guided editors \citep{ren2025gen3c,yu2025trajectorycrafter,bai2025recammaster,cao2025uni3c,liu2025shapeformotion,yue2026videophysedit} extract point clouds, meshes, or rigid-body scenes from existing frames for camera or single-object control, whereas ProxyEditor synthesizes open-ended edit-local 3D programs directly from free-form language across temporal, causal reasoning, reference, and spatial tasks.
Finally, recent code-to-video and proxy-guided generation frameworks \citep{liang2026codevideomodel,li2026videococo,fang2026coder,wang2026videocoder,ji2026codadavinci,hou2026worlddraft,zhou2026proxyup,chen2026dar,tang2026proxygenbench} target text-to-video from scratch, rebuild full scenes, or leave the generator frozen.
ProxyEditor instead targets source-grounded editing with low-cost edit-local proxies and unlocks cross-track generalization via lightweight adaptation.

We evaluate ProxyEditor on OmniEdit-Bench \citep{miao2026omniedit} across all four visual tracks after training exclusively on ProxyTemp-5K, with zero Spatial, Reasoning, or Reference training pairs.
Built on an open-weight INT8 MiniMax-H3 backbone, ProxyEditor improves the base model by 27.2\% overall, including 93.2\% on Temporal edits and zero-shot gains of 45.8\% on Reasoning, 25.1\% on Reference, and 7.2\% on Spatial, surpassing all evaluated open- and closed-source editors (Figure~\ref{fig:teaser}c): outperforming MiniMax-H3 (Proprietary) by 9.0\%, Wan 3.0 by 10.5\%, and Seedance 2.5 by 30.3\% overall.
Controlled ablations under identical ProxyTemp-5K supervision confirm that these gains and zero-shot cross-track transfer stem from the 3D proxy interface rather than fine-tuning alone, outperforming direct text-conditioned LoRA by 10.2\% overall (+32.0\% on zero-shot Reasoning, +14.3\% on Reference, and +18.6\% on Temporal).
Moreover, this decoupled design is modular across both coding planners and video backbones, maintaining performance with Claude Opus 5.5 \citep{anthropic2026opus55} without retraining and lifting Wan2.2-VACE by $1.72\times$ over its base.
Without retraining, ProxyEditor also transfers zero-shot to two independent external benchmarks.
On the physical counterfactual benchmark PhyCoVE \citep{yue2026phycove}, it ranks first at 14.1\% Joint success ahead of Seedance 2.5, MiniMax-H3 (Proprietary), Wan 3.0, and Kling 4.0.
On the compositional benchmark CoVEBench \citep{wu2026covebench}, it lifts H3-Open (INT8) by +11.3 Union Accuracy, surpassing MiniMax-H3 (Proprietary), Kling 4.0, and Seedance 2.5 while remaining competitive with Wan 3.0.

Our contributions are summarized as follows:
\begin{itemize}
  \item \textbf{Edit-local 3D proxies and structured proxy compiler.} We decouple open-world planning from pixel synthesis via a source-grounded structural delta representation paired with our Edit-Local Proxy Compiler, a plan-compile-verify-patch pipeline that lowers proxy generation cost by over an order of magnitude.
  \item \textbf{Task-agnostic structural rendering and zero-shot generalization.} We show through identical-data controls that single-track temporal proxy adaptation yields a task-agnostic structural renderer, substantially improving in-domain temporal editing while transferring zero-shot across unseen editing tasks and benchmarks.
  \item \textbf{Open-weight video generator surpassing closed-source editors.} We demonstrate that an open-weight INT8 MiniMax-H3 generator adapted solely on ProxyTemp-5K outperforms MiniMax-H3 (Proprietary), Wan 3.0, and Seedance 2.5 on OmniEdit-Bench, achieves state-of-the-art zero-shot performance on PhyCoVE, and remains competitive with leading closed-source editors on CoVEBench at low proxy cost.
\end{itemize}

\section{ProxyEditor}
\label{sec:method}

\begin{figure*}[t]
  \centering
  \includegraphics[width=\textwidth]{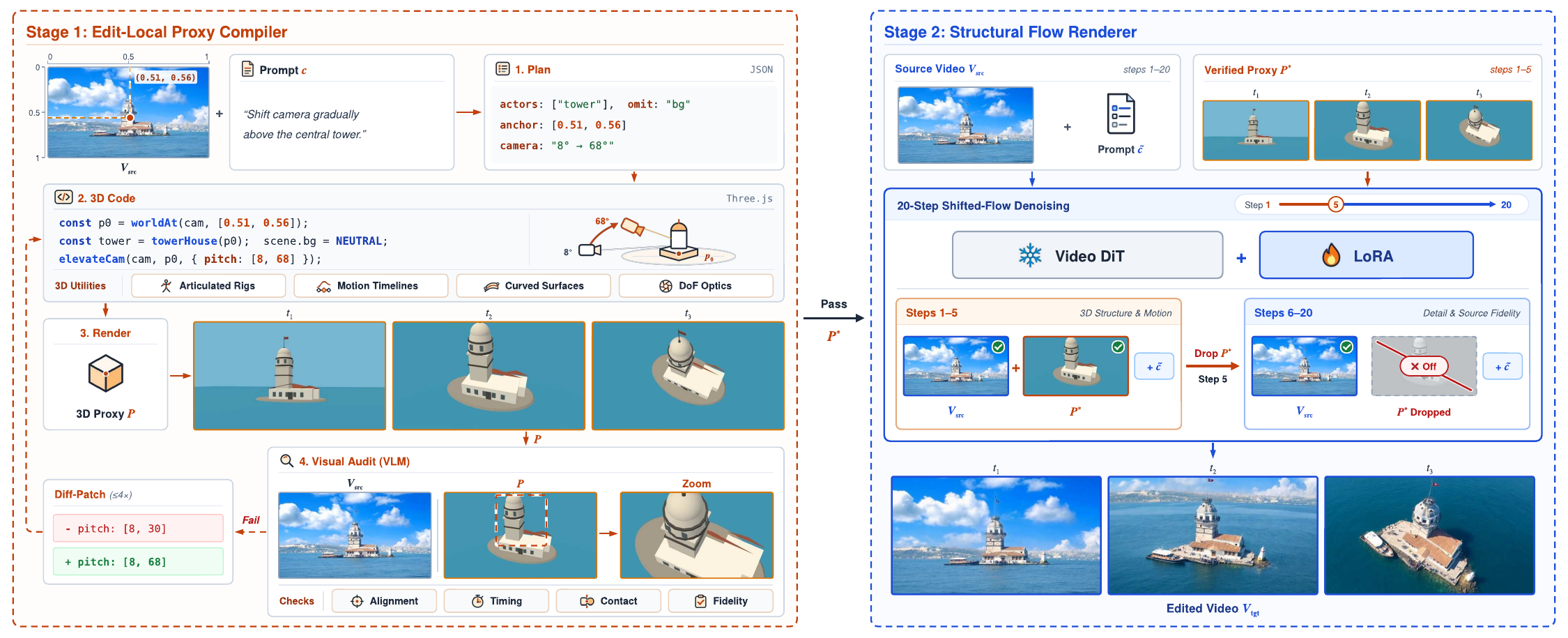}
  \caption{\textbf{ProxyEditor factorizes video editing into edit-local 3D proxy compilation and structural flow rendering.}
  \textbf{Stage~1:} Given coordinate-annotated source frames $V_{\mathrm{src}}$ and edit input $(c, R)$, our Edit-Local Proxy Compiler plans, compiles modular Three.js code with lightweight pre-checks, renders an edit-local 3D proxy $P$, and refines errors via paired visual audit and exact diff-patch repairs.
  \textbf{Stage~2:} A lightweight LoRA adapter on frozen MiniMax-H3 (INT8) injects the verified proxy $P^*$ during early shifted-flow steps while retaining $V_{\mathrm{src}}$ throughout, learning a task-agnostic structural renderer from ProxyTemp-5K alone.}
  \label{fig:overview}
\end{figure*}

ProxyEditor factorizes instruction-guided video editing into two decoupled stages (Figure~\ref{fig:overview}).
In Stage~1, our \emph{Edit-Local Proxy Compiler} translates the source video, editing instruction, and optional reference media into a compact \emph{edit-local executable 3D proxy} that encodes only the timing, geometric, kinematic, and contact delta required by the edit (Section~\ref{sec:method_compiler}).
In Stage~2, an adapted open-weight video flow-matching generator synthesizes photorealistic edited video conditioned jointly on the source video and the 3D proxy (Section~\ref{sec:method_mechanism}).
We begin with the factorized editing formulation and flow-matching preliminaries.

\subsection{Formulation and Preliminaries}
\label{sec:method_formulation}

Let $V_{\mathrm{src}} \in \mathbb{R}^{F \times H \times W \times 3}$ denote an observed source clip with $F$ frames, $c$ a natural-language editing instruction, and $R$ optional reference media such as a reference image or video clip.
Conventional video editors train a monolithic conditional generator $p_\theta(V_{\mathrm{tgt}} \mid V_{\mathrm{src}}, c, R)$ to infer both open-world spatio-temporal plans and pixel-level rendering directly inside diffusion weights.
ProxyEditor instead introduces an explicit executable 3D proxy video $P = \mathcal{R}(\Pi)$ produced by deterministic rendering $\mathcal{R}$ of a Three.js scene program $\Pi$, factorizing the editing distribution as
\begin{equation}
\begin{aligned}
  &p(V_{\mathrm{tgt}} \mid V_{\mathrm{src}}, c, R) \\
  &\quad = \int p_{\theta + \Delta\theta}(V_{\mathrm{tgt}} \mid V_{\mathrm{src}}, P, \tilde{c}, R) \\
  &\qquad\quad \cdot p_{\mathrm{agent}}(P \mid V_{\mathrm{src}}, c, R) \, \mathrm{d}P,
\end{aligned}
  \label{eq:factorization}
\end{equation}
where $\tilde{c}$ augments $c$ with a concise structural rendering prompt and $\Delta\theta$ denotes trainable parameter updates applied to pretrained backbone weights $\theta$.
At inference, Stage~1 produces a verified proxy program $\Pi^*$ and its deterministic rendering $P^* = \mathcal{R}(\Pi^*)$, which Stage~2 combines with $V_{\mathrm{src}}$ to synthesize the edited video $V_{\mathrm{tgt}}$.

Stage~2 builds on a pretrained shifted rectified-flow video transformer \citep{lipman2023flowmatching,minimax2026h3}.
Given a clean target video latent $z_0 = \mathcal{E}(V_{\mathrm{tgt}})$ and Gaussian noise $\epsilon \sim \mathcal{N}(0, I)$, linear interpolation defines noisy latents $z_\sigma = (1 - \sigma) z_0 + \sigma \epsilon$ with ground-truth velocity $v^* = \epsilon - z_0$.
Noise levels follow a shifted schedule
\begin{equation}
  \sigma(u) = \frac{s \, u}{1 + (s - 1) \, u}, \qquad u \in [0, 1],
  \label{eq:shifted_sigma}
\end{equation}
with video shift $s = 12.0$.
This schedule allocates denser resolution to high-noise timesteps where global structure and motion emerge across $T = 20$ Euler inference steps.
During conditioning, mild reference-noise augmentation prevents brittle identity copying (Appendix~\ref{app:implementation}).

\subsection{Edit-Local 3D Proxies and Proxy Compiler}
\label{sec:method_compiler}

\paragraph{Edit-Local Structural Delta Principle.}
Code-to-video frameworks for text-to-video generation synthesize complete 3D environments from scratch \citep{liang2026codevideomodel,li2026videococo,hou2026worlddraft}.
In source-grounded video editing, full-scene reconstruction is both redundant and cost-prohibitive.
The observed source clip $V_{\mathrm{src}}$ already provides lighting, unedited scene geometry, surface textures, and unchanged subject identity.
Rebuilding unchanged scene regions in 3D code inflates agent token budgets by over an order of magnitude and diverts modeling effort away from the core edited dynamics and physical reasoning.

We therefore define $P = \mathcal{R}(\Pi)$ to capture strictly the \emph{edit-local structural delta} $\Delta S$ over a uniform neutral canvas.
The program $\Pi$ instantiates only actively edited objects and actors, directly contacted props or occluders, kinematic trajectories, shape deformations, and minimal edit-relevant color cues required by $(c, R)$.
Everything invariant remains solely in $V_{\mathrm{src}}$.
Despite its compact form, this single visual interface unifies temporal choreography, causal interactions, reference-guided transfer, and spatial edits.

\paragraph{Edit-Local Proxy Compiler.}
To generate accurate edit-local proxies at low cost, we design Stage~1 as a four-stage plan-compile-verify-patch pipeline (Figure~\ref{fig:overview}).
\begin{enumerate}
  \item \textbf{Coordinate-grounded planning.} Source keyframes are annotated with normalized screen-space coordinate rulers and passed with $(c, R)$ to a multimodal coding agent. Before coding, it emits a structured JSON plan separating edited actors to model from unchanged scene elements to omit, along with contact anchors, occlusion bounds, and event timestamps.
  \item \textbf{Modular compilation and scope auditing.} Following this plan, the agent writes a concise Three.js script using reusable utilities for articulated rigs, keyframed motion timelines, curved surfaces, and depth-of-field optics. Before headless rendering produces $P$, an automated audit verifies format validity, neutral backdrop, and tagged mesh scope so no static scenery leaks in.
  \item \textbf{Paired event-frame visual verification.} The compiler automatically extracts paired source-and-proxy frame grids aligned to the plan's key event timestamps, supplemented by local zoom crops around contact or deformation zones. A multimodal reviewer inspects these paired grids for spatial alignment, motion timing, physical contact, and instruction fidelity.
  \item \textbf{Targeted diff-patch repair.} When verification flags an error, the agent edits only failing parameters or geometry via exact search-and-replace patches rather than rewriting from scratch, capped at four rounds.
\end{enumerate}

\paragraph{Offline Curation vs.\ Test-Time Protocol.}
During offline curation of ProxyTemp-5K from an in-house corpus of paired temporal video edits, we run the compiler in a target-aligned mode: the agent observes both source and ground-truth target keyframes and verifies $P$ directly against $V_{\mathrm{tgt}}$ so that the training proxy closely matches the target video's timing, trajectories, and geometry (full pipeline and filtering details in Appendix~\ref{app:curation}).
At test time, the compiler receives strictly $(V_{\mathrm{src}}, c, R)$ with zero access to target footage.

\subsection{Task-Agnostic Structural Rendering}
\label{sec:method_mechanism}

\paragraph{Lightweight Structural Adapter.}
Because pretrained video generators are not natively trained to follow edit-local 3D proxy videos over neutral backdrops, training-free conditioning often introduces shading artifacts or ignores fine geometric cues.
We adapt the open-weight MiniMax-H3 (INT8) backbone $\theta$ with a lightweight LoRA adapter $\Delta\theta$ \citep{hu2022lora}, training it exclusively on ProxyTemp-5K tuples $(V_{\mathrm{src}}, P, V_{\mathrm{tgt}}, \tilde{c})$ with zero Spatial, Reasoning, or Reference pairs.
Training minimizes the backbone's native shifted flow-matching objective over video latents,
\begin{equation}
  \mathcal{L}(\Delta\theta)
  = \mathbb{E}\!\left[\,
    w(\sigma)\,\big\|\hat{v}_{\theta+\Delta\theta}(z_\sigma, \sigma, C(\sigma)) - v^*\big\|_2^2
  \,\right],
  \label{eq:loss}
\end{equation}
where $\hat{v}_{\theta+\Delta\theta}$ denotes the backbone's classifier-free-guided velocity prediction under conditioning stream $C(\sigma)$ defined below, and $w(\sigma)$ is the native schedule loss weight (optimization details in Section~\ref{sec:exp_setup} and Appendix~\ref{app:implementation}).

\paragraph{Early-Step Proxy Conditioning.}
Following early-step visual proxy conditioning in code-to-video generation \citep{liang2026codevideomodel}, our conditioning stream $C(\sigma)$ injects the proxy only during high-noise structural formation while preserving source video conditioning throughout denoising,
\begin{equation}
  C(\sigma) =
  \begin{cases}
    [V_{\mathrm{src}}, P, \tilde{c}, R], & \sigma > \sigma_{\mathrm{cut}}, \\
    [V_{\mathrm{src}}, \tilde{c}, R],    & \sigma \le \sigma_{\mathrm{cut}},
  \end{cases}
  \label{eq:early_step}
\end{equation}
where $\sigma_{\mathrm{cut}} = \sigma_5 \approx 0.973$ matches the first five steps of the 20-step shifted schedule in both training and inference.
Early proxy conditioning establishes the desired spatio-temporal layout and motion, whereas prolonged conditioning over-constrains low-noise refinement to the coarse proxy and degrades photorealism and source preservation.
Removing $P$ at low noise while keeping $V_{\mathrm{src}}$ active throughout lets the generator refine the established structure into photorealistic details while preserving unchanged source appearance.

\paragraph{Why Single-Track Training Generalizes Across Tracks.}
Proxy factorization changes the conditional distribution learned by $\Delta\theta$.
Direct text-conditioned fine-tuning (No-Proxy LoRA) learns $p(V_{\mathrm{tgt}} \mid V_{\mathrm{src}}, c, R)$ end-to-end, so temporal-only supervision causes it to overfit to narrow text-to-motion correlations and suffer distribution shift on unseen editing tasks.
Under Equation~\eqref{eq:factorization}, Stage~1 absorbs task-specific semantic and physical planning into a unified edit-local 3D proxy $P$ before Stage~2 runs.
Because the conditional rendering mapping $p_{\theta + \Delta\theta}(V_{\mathrm{tgt}} \mid V_{\mathrm{src}}, P, \tilde{c}, R)$ remains largely invariant across tasks, single-track supervision suffices to train a \emph{task-agnostic structural renderer}.

\section{Experiments}
\label{sec:exp}

Our experiments evaluate ProxyEditor along three axes.
First, we test whether adapting an open-weight backbone with edit-local 3D proxies on ProxyTemp-5K delivers strong in-domain Temporal gains alongside zero-shot transfer across unseen tracks and external benchmarks, surpassing frontier closed-source editors (Section~\ref{sec:exp_main}).
Second, we examine sample-efficiency scaling against identical-data text-only fine-tuning (Section~\ref{sec:exp_scaling}).
Third, we dissect compiler cost reductions and ablate proxy adaptation, proxy scope, cross-planner and cross-backbone transfer, conditioning schedules, and repair budgets (Section~\ref{sec:exp_ablation}).

\subsection{Experimental Setup}
\label{sec:exp_setup}

\paragraph{Single-Track Training Corpus.}
All trained models use \textbf{ProxyTemp-5K}, constructed atop an in-house single-track corpus of 5,352 paired temporal video edits spanning diverse temporal editing categories (such as temporal delay, speed change, order reversal, and gradual state transition).
Critically, ProxyTemp-5K is disjoint from all evaluation benchmarks and contains \emph{zero} Spatial, Reasoning, or Reference editing pairs.
Offline training proxies use our proxy compiler in target-aligned mode (Appendix~\ref{app:curation}).

\paragraph{Benchmarks and Metrics.}
Our primary benchmark is OmniEdit-Bench \citep{miao2026omniedit}, complemented by zero-shot external evaluations on PhyCoVE \citep{yue2026phycove} and CoVEBench \citep{wu2026covebench}.
Excluding OmniEdit-Bench's 100 audio tasks leaves 690 visual editing tasks across four tracks: Spatial (240), Temporal (200), Reasoning (50), and Reference (200).
Following the official protocol, Gemini-3.1-Pro \citep{google2026gemini31} scores each clip on a 0--5 scale across Overall quality (accuracy-gated aggregation) and four dimensions covering Accuracy, Preservation, Realism, and Consistency.
\citet{miao2026omniedit} validate this evaluator against human raters at Spearman $\rho = 0.934$ and ranking consistency $\tau = 0.98$.
To guard against single-judge bias, we further validate our main OmniEdit-Bench comparisons with an independent cross-family VLM judge, GPT-6.2-Sol \citep{openai2026gpt62} (Pearson $r = 0.996$, $p < 10^{-3}$, Appendix~\ref{app:obj_metrics}), and a blind human preference study (Appendix~\ref{app:human_eval}).

\paragraph{Baselines.}
On OmniEdit-Bench, we compare ProxyEditor against eight closed-source end-to-end editors, including MiniMax-H3 (Proprietary), Wan 3.0, Seedance 2.5, and Kling 4.0.
We also evaluate three recent open-source end-to-end editors under the identical protocol: VideoCoF \citep{yang2026videocof}, Kiwi-Edit \citep{lin2026kiwiedit}, and JoyAI-Video-Edit 1.1 \citep{xiao2026joyai}.
For 2D keyframe-proxy editors, we include official NovaEdit \citep{pan2026nova} (Wan2.1-1.3B) and AVE (H3-Open), which transfers AVE's training-free multi-anchor pipeline \citep{wang2026ave} directly onto our identical MiniMax-H3 (INT8) backbone.
Finally, we compare ProxyEditor against unadapted H3-Open (INT8) \citep{minimax2026h3} and identical-data No-Proxy LoRA, alongside controlled ablations on proxy scope, cross-planner and cross-backbone transfer, and conditioning schedules.

\paragraph{Implementation Details.}
Stage~1 uses Kimi K3.1 Pro \citep{kimi2026k3} as the default multimodal coding agent with up to four repair rounds.
For Stage~2, both ProxyEditor and No-Proxy LoRA attach rank-32 adapters ($\alpha = 32$) to all attention and MLP projections in BF16 compute with FP32 adapter weights, trained for 1 epoch with effective batch size 24 using AdamW (learning rate $10^{-4}$, weight decay $0.01$, gradient clip $1.0$).
Inference renders $960 \times 544$ clips at 24 FPS using $T = 20$ shifted Euler steps ($s = 12.0$) and early-step conditioning ($\sigma_{\mathrm{cut}} = \sigma_5 \approx 0.973$).
All open-weight MiniMax-H3 variants use the official Gemini-3.1-Pro prompt enhancer for fair comparison, and complete hyperparameters and compiler specifications appear in Appendix~\ref{app:implementation}.

\subsection{Main Results and Zero-Shot Transfer}
\label{sec:exp_main}

\begin{figure*}[t]
  \centering
  \includegraphics[width=\textwidth]{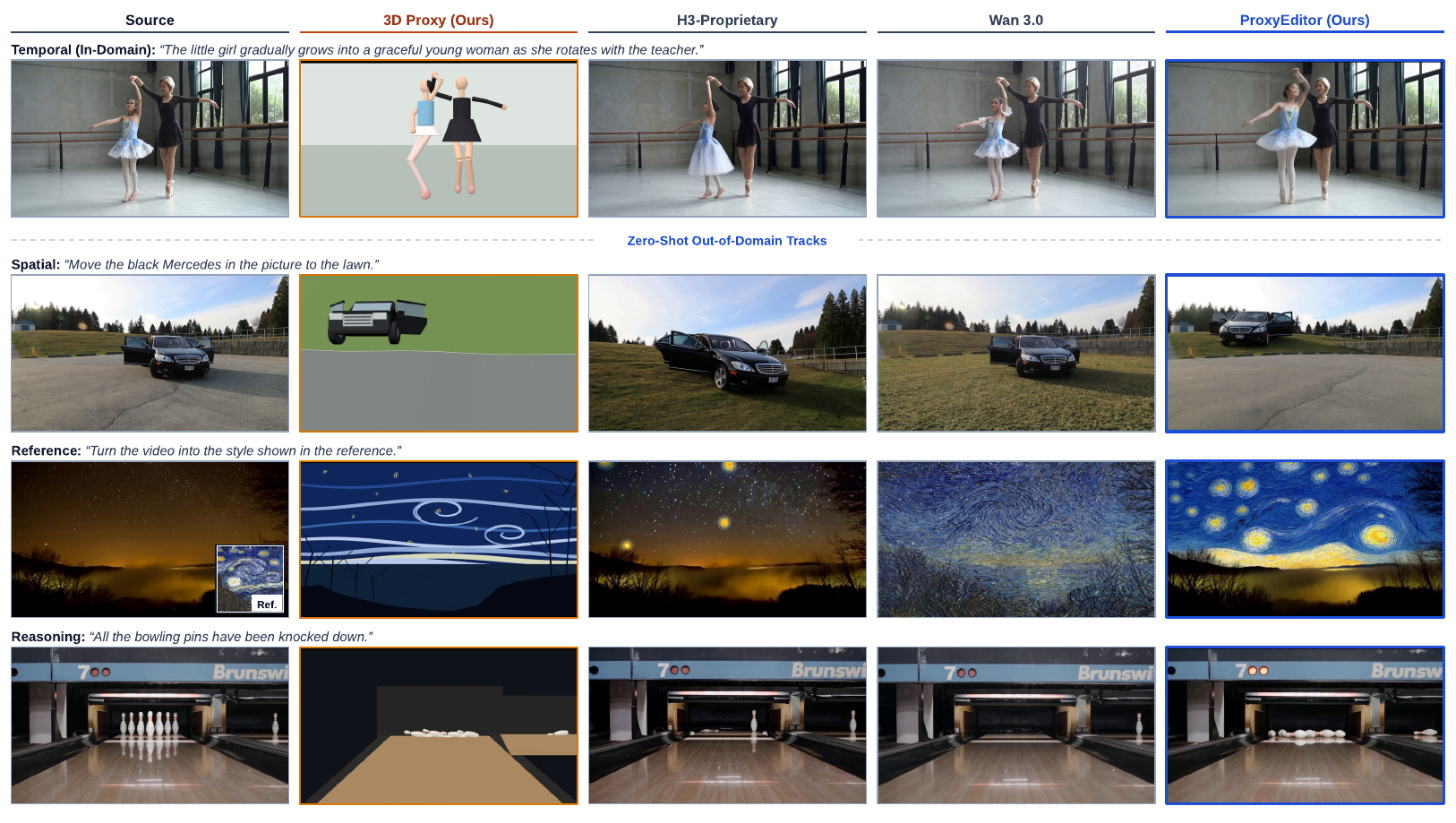}
  \caption{\textbf{ProxyEditor executes complex temporal choreography and zero-shot edits across all four OmniEdit-Bench tracks.}
  Qualitative comparison across in-domain Temporal (Row 1) and all three unseen zero-shot tracks---Spatial, Reference, and Reasoning (Rows 2--4), showing the source video, our edit-local 3D proxy, H3-Proprietary, Wan 3.0, and ProxyEditor.}
  \label{fig:qualitative}
\end{figure*}

\begin{table}[t]
  \centering
  \caption{\textbf{Main results on OmniEdit-Bench.}
  Best/second-best scores are bold/underlined; dashes (--) mark unsupported tracks.}
  \label{tab:main}
  \setlength{\tabcolsep}{1.8pt}
  \scriptsize
  \resizebox{\columnwidth}{!}{%
  \begin{tabular}{@{}l c cccc@{}}
    \toprule
    \textbf{Method} & \textbf{Overall} & \textbf{Spatial} & \textbf{Temporal} & \textbf{Reasoning} & \textbf{Reference} \\
    \midrule
    \multicolumn{6}{c}{\textit{Closed-Source End-to-End Editors}} \\
    Grok Imagine & 1.22 & 2.59 & 0.75 & 0.90 & 0.66 \\
    Runway Aleph & 1.33 & 2.71 & 0.83 & 1.02 & 0.76 \\
    Seedance 2.0 & 1.87 & 2.85 & 1.26 & 1.49 & -- \\
    Wan2.7-Edit & 2.12 & 3.49 & 1.45 & 1.23 & 2.32 \\
    Kling 4.0 & 2.39 & 3.44 & 1.06 & 1.46 & 2.71 \\
    Seedance 2.5 & 2.56 & 3.72 & 1.31 & 1.60 & 2.63 \\
    Wan 3.0 & 3.02 & \textbf{4.09} & 2.09 & 1.67 & 3.00 \\
    H3-Proprietary & \underline{3.06} & 3.94 & 2.00 & \underline{2.50} & \underline{3.37} \\
    \midrule
    \multicolumn{6}{c}{\textit{Open-Source End-to-End Editors}} \\
    VideoCoF & 0.91 & 1.28 & 0.58 & 0.45 & -- \\
    Kiwi-Edit & 1.45 & 2.15 & 0.82 & 0.66 & 1.39 \\
    JoyAI-Video-Edit 1.1 & 2.03 & 3.02 & 0.85 & 1.36 & 2.57 \\
    \midrule
    \multicolumn{6}{c}{\textit{2D Keyframe-Proxy Editors}} \\
    NovaEdit & 1.18 & 1.63 & 0.58 & 0.70 & 1.37 \\
    AVE (H3-Open) & 2.90 & 3.52 & \underline{2.28} & 1.98 & 3.01 \\
    \midrule
    \multicolumn{6}{c}{\textit{Open-Weight Backbone (MiniMax-H3 INT8)}} \\
    H3-Open (INT8) & 2.62 & 3.76 & 1.30 & 1.98 & 2.77 \\
    \textbf{ProxyEditor (Ours)} & \textbf{3.34} & \underline{4.03} & \textbf{2.51} & \textbf{2.88} & \textbf{3.47} \\
    \bottomrule
  \end{tabular}%
  }
\end{table}

\paragraph{Strong In-Domain Gains and Zero-Shot Transfer.}
Table~\ref{tab:main} reports the OmniEdit-Bench comparison across eight closed-source end-to-end editors, three open-source end-to-end editors, two 2D keyframe-proxy editors, and our open-weight backbone.
Open-source end-to-end editors reach up to 3.02 on Spatial edits yet score at most 0.85 on Temporal and 1.36 on Reasoning.
Even frontier closed-source editors reach 3.72 to 4.09 on Spatial while scoring at most 2.09 on Temporal, 2.50 on Reasoning, and 3.37 on Reference.
Trained solely on ProxyTemp-5K, ProxyEditor lifts the open-weight MiniMax-H3 (INT8) backbone by 27.2\% to 3.34 overall, reaching 2.51 on in-domain Temporal (+93.2\%), 2.88 on zero-shot Reasoning (+45.8\%), 3.47 on Reference (+25.1\%), and 4.03 on Spatial (+7.2\%)---exceeding the ceilings of all open- and closed-source end-to-end baselines on Temporal, Reasoning, and Reference.
Single-track proxy adaptation thus unlocks strong in-domain and zero-shot gains without multi-track supervision.

\paragraph{Comparison with 2D Keyframe-Proxy Editors.}
Official NovaEdit scores 1.18 overall, whereas AVE (H3-Open) lifts H3-Open from 2.62 to 2.90 yet leaves zero-shot Reasoning unchanged (1.98) and still trails Wan 3.0 and H3-Proprietary.
ProxyEditor surpasses AVE (H3-Open) by +0.44 overall and wins all four tracks, led by +0.90 on Reasoning and +0.51 on Spatial.
On the sub-metrics (Appendix~\ref{app:submetrics}), it also maintains far stronger source preservation (4.15 vs.\ 3.30) and temporal consistency (4.16 vs.\ 2.98), validating continuous edit-local 3D proxies over sparse 2D keyframes.

\paragraph{Surpassing Closed-Source Frontier Editors.}
Examining the three strongest commercial baselines in Table~\ref{tab:main}, ProxyEditor beats MiniMax-H3 (Proprietary) by +0.28 overall and Seedance 2.5 by +0.78 while winning all four tracks against both, and leads Wan 3.0 by +0.32 overall (+1.21 on Reasoning, trailing by only 0.06 on Spatial).
Our blind human preference study against Wan 3.0 corroborates this advantage, favoring ProxyEditor by a +22.5\% net margin with positive margins on every track (Fleiss' $\kappa = 0.63$, Appendix~\ref{app:human_eval}).
Across all three commercial editors, the widest margins consistently arise on Temporal and Reasoning edits, showing that offloading planning to executable 3D proxies enables an open-weight backbone to outperform proprietary systems on structure- and timing-critical tasks.

\begin{table*}[t]
  \centering
  \caption{\textbf{Zero-shot evaluation on external benchmarks: PhyCoVE and CoVEBench.}
  PhyCoVE commercial scores follow \citet{yue2026phycove}. Bold and underline mark the best and second-best scores.}
  \label{tab:external}
  \footnotesize
  \setlength{\tabcolsep}{0pt}
  \begin{tabular*}{\linewidth}{@{\extracolsep{\fill}}l cccc cccc@{}}
    \toprule
    & \multicolumn{4}{c}{\textbf{PhyCoVE \citep{yue2026phycove}}} & \multicolumn{4}{c}{\textbf{CoVEBench \citep{wu2026covebench}}} \\
    \cmidrule(lr){2-5} \cmidrule(lr){6-9}
    \textbf{Method} & \textbf{Joint (\%) $\uparrow$} & \textbf{EA $\uparrow$} & \textbf{CF $\uparrow$} & \textbf{PC $\uparrow$} & \textbf{UAS $\uparrow$} & \textbf{IFS $\uparrow$} & \textbf{VRS $\uparrow$} & \textbf{SEM $\uparrow$} \\
    \midrule
    \multicolumn{9}{c}{\textit{Commercial Editors}} \\
    Kling 4.0 & 8.3 & 1.88 & 0.107 & 4.41 & 65.63 & 82.21 & 83.36 & 92.76 \\
    Seedance 2.5 & \underline{12.0} & 2.07 & 0.126 & 4.42 & 62.00 & 79.26 & 79.91 & \underline{94.66} \\
    H3-Proprietary & 11.1 & \underline{2.20} & 0.134 & 4.39 & 70.77 & 85.26 & 85.40 & 93.60 \\
    Wan 3.0 & 9.9 & 1.99 & 0.113 & 4.41 & \textbf{77.08} & \textbf{89.94} & \textbf{89.36} & 94.45 \\
    \midrule
    \multicolumn{9}{c}{\textit{Open-Weight Backbone (MiniMax-H3 INT8)}} \\
    H3-Open (INT8) & 8.6 & 1.91 & \underline{0.145} & \textbf{4.74} & 63.48 & 79.17 & 81.36 & \textbf{95.05} \\
    \textbf{ProxyEditor (Ours)} & \textbf{14.1} & \textbf{2.47} & \textbf{0.162} & \underline{4.54} & \underline{74.77} & \underline{88.78} & \underline{86.70} & 91.83 \\
    \bottomrule
  \end{tabular*}
\end{table*}

\begin{figure*}[t]
  \centering
  \includegraphics[width=\textwidth]{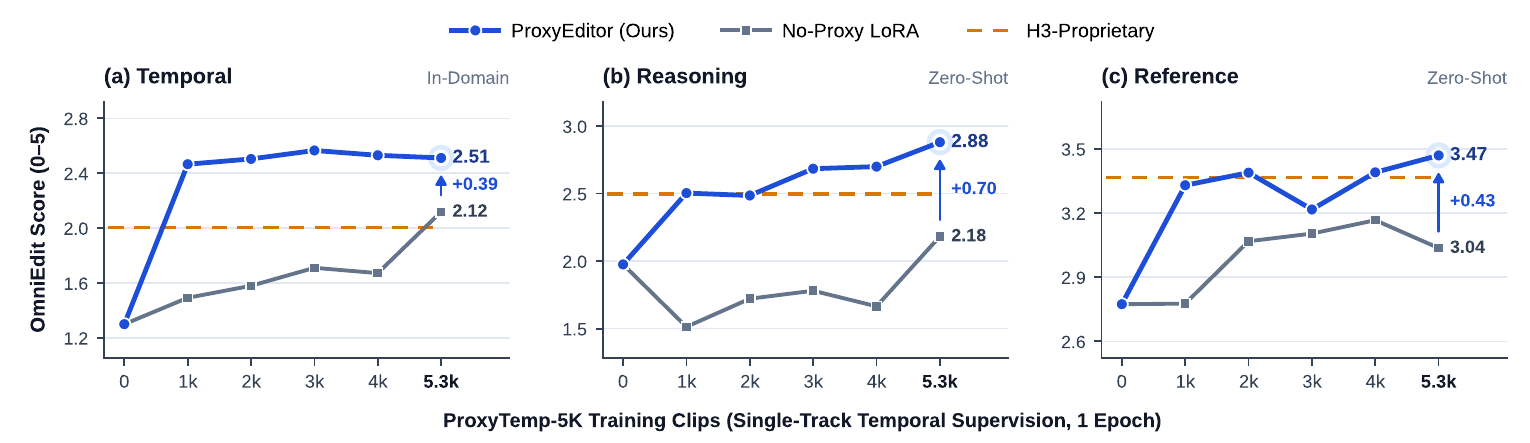}
  \caption{\textbf{Sample-efficiency scaling on OmniEdit-Bench.}
  Evaluated across ProxyTemp-5K training budgets on (a) in-domain Temporal, (b) zero-shot Reasoning, and (c) zero-shot Reference, ProxyEditor surpasses full-data No-Proxy LoRA after just 1k clips and outperforms closed-source H3-Proprietary across all three tracks.}
  \label{fig:scaling}
\end{figure*}

\paragraph{Qualitative Results.}
Figure~\ref{fig:qualitative} illustrates representative OmniEdit-Bench edits across in-domain Temporal and all three unseen zero-shot tracks (Spatial, Reference, and Reasoning).
In Row~1 (Temporal growth), ProxyEditor realizes continuous height growth anchored by the edit-local proxy, whereas both closed-source baselines leave the girl child-sized.
In Row~2 (Spatial repositioning), the edit-local 3D proxy specifies only the relocated black Mercedes on the background lawn while omitting static surroundings, allowing ProxyEditor to move the car and preserve the foreground asphalt lot, whereas baselines turn the entire asphalt lot into grass.
In Row~3 (Reference style), the proxy encodes coarse chromatic and swirling-brushstroke cues from the Van Gogh reference, enabling ProxyEditor to transfer the starry-night painting style while preserving the glowing horizon and misty foreground silhouettes, whereas baselines either leave the sky largely photographic or wash out the original layout.
In Row~4 (Reasoning), the 3D bowling-pin contact geometry guides ProxyEditor to knock down all pins with plausible scattering and lane reflections, whereas baselines leave a pin standing or erase the pins altogether.

\paragraph{Zero-Shot Generalization on External Benchmarks.}
To test transfer beyond OmniEdit-Bench, Table~\ref{tab:external} evaluates ProxyEditor, trained solely on ProxyTemp-5K, zero-shot on \textbf{PhyCoVE} \citep{yue2026phycove} for physical counterfactual editing and \textbf{CoVEBench} \citep{wu2026covebench} for compositional editing, with detailed metric definitions in Appendices~\ref{app:phycove} and~\ref{app:covebench}.
On PhyCoVE, ProxyEditor lifts H3-Open from 8.6\% to 14.1\% Joint pass rate and ranks first on all three core edit-following metrics ahead of all four commercial editors.
On CoVEBench, ProxyEditor lifts H3-Open by +11.3 Union Accuracy to 74.77, surpassing H3-Proprietary, Kling 4.0, and Seedance 2.5 while remaining closely competitive with Wan 3.0.
Notably, commercial editors specialize sharply across suites: Seedance 2.5 leads commercial models on PhyCoVE yet ranks last on CoVEBench, whereas Wan 3.0 leads CoVEBench yet trails on PhyCoVE.
By contrast, ProxyEditor is the only evaluated model ranking in the top two across both external benchmarks simultaneously, confirming that edit-local 3D proxy rendering generalizes robustly across distinct editing domains and evaluation suites.

\begin{figure*}[t]
  \centering
  \includegraphics[width=\textwidth]{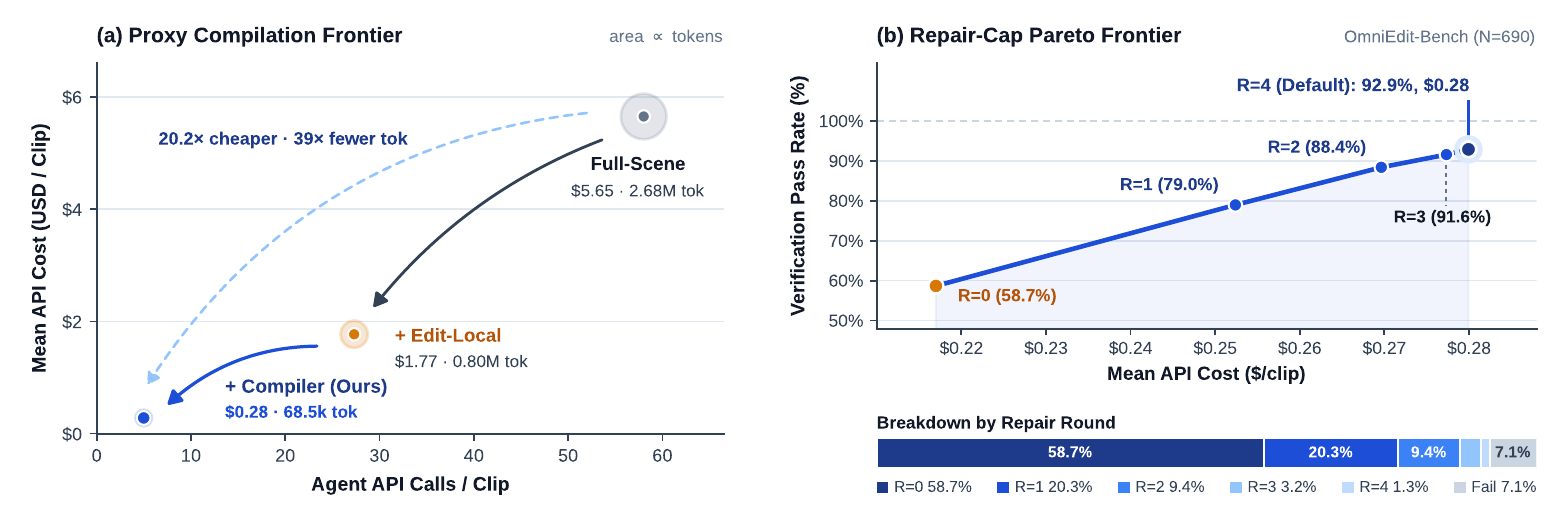}
  \caption{\textbf{Stage~1 compiler efficiency and repair-budget frontier on OmniEdit-Bench.}
  (a) Per-clip cost, API calls, and token footprint across proxy compiler regimes under identical API pricing.
  (b) Visual verification pass rate versus per-clip cost across repair caps $R \in \{0,\dots,4\}$ (top) and per-round pass breakdown (bottom).}
  \label{fig:pareto}
\end{figure*}

\begin{table*}[t]
  \centering
  \caption{\textbf{Controlled ablations on OmniEdit-Bench.}}
  \label{tab:ablation}
  \setlength{\tabcolsep}{3.2pt}
  \small
  \resizebox{\textwidth}{!}{%
  \begin{tabular}{@{}l l c cccc c@{}}
    \toprule
    \textbf{Ablation Group} & \textbf{Variant} & \textbf{Overall} & \textbf{Spatial} & \textbf{Temporal} & \textbf{Reasoning} & \textbf{Reference} & \textbf{\$/Clip} \\
    \midrule
    \multirow{4}{*}{(a) $2 \times 2$ Adaptation}
      & H3-Open & 2.62 & 3.76 & 1.30 & 1.98 & 2.77 & \$0.00 \\
      & H3-Open + Proxy (Training-Free) & 2.77 & 3.66 & 1.92 & 1.98 & 3.07 & \$0.28 \\
      & No-Proxy LoRA (ProxyTemp-5K) & 3.03 & 3.95 & 2.12 & 2.18 & 3.04 & \$0.00 \\
      & \textbf{ProxyEditor (LoRA + Proxy, Ours)} & \textbf{3.34} & \textbf{4.03} & \textbf{2.51} & \textbf{2.88} & \textbf{3.47} & \$0.28 \\
    \midrule
    \multirow{2}{*}{(b) Proxy Scope}
      & Full-Scene 3D Proxy (Unconstrained) & \textbf{3.37} & \textbf{4.07} & \textbf{2.60} & 2.33 & \textbf{3.58} & \$5.65 \\
      & \textbf{Edit-Local 3D Proxy (Ours)} & 3.34 & 4.03 & 2.51 & \textbf{2.88} & 3.47 & \$0.28 \\
    \midrule
    \multirow{2}{*}{(c) Stage~1 Planner}
      & \textbf{Kimi K3.1 Pro (Trained Planner, Ours)} & 3.34 & \textbf{4.03} & \textbf{2.51} & \textbf{2.88} & 3.47 & \$0.28 \\
      & Claude Opus 5.5 (Zero-Retraining Swap) & \textbf{3.35} & 3.96 & 2.42 & 2.83 & \textbf{3.73} & \$0.46 \\
    \midrule
    \multirow{2}{*}{(d) Stage~2 Backbone}
      & Wan2.2-VACE & 1.17 & 1.64 & 0.61 & 0.96 & 1.23 & \$0.00 \\
      & \textbf{Wan2.2-VACE + ProxyEditor (Ours)} & \textbf{2.02} & \textbf{2.42} & \textbf{1.58} & \textbf{1.22} & \textbf{2.17} & \$0.28 \\
    \bottomrule
  \end{tabular}%
  }
\end{table*}

\subsection{Sample-Efficiency Scaling}
\label{sec:exp_scaling}

To evaluate sample efficiency and cross-track transfer, Figure~\ref{fig:scaling} compares intermediate checkpoints of ProxyEditor and No-Proxy LoRA, which fine-tunes the same backbone on identical pairs without 3D proxies, from 0 to 5.3k ProxyTemp-5K clips on OmniEdit-Bench.
Because Stage~1 offloads kinematic and causal planning into executable 3D code, Stage~2 focuses purely on structural rendering onto $V_{\mathrm{src}}$, reaching 3.23 overall after just 1,008 clips and surpassing full-data No-Proxy LoRA at 3.03 for over $5.3\times$ higher sample efficiency.
On in-domain Temporal edits (Figure~\ref{fig:scaling}a), ProxyEditor jumps rapidly within the first 1k clips and stays above H3-Proprietary throughout training, reaching 2.51 at 5.3k clips, whereas No-Proxy LoRA climbs only gradually to 2.12.
On unseen zero-shot tracks (Figure~\ref{fig:scaling}b--c), ProxyEditor improves steadily with training scale---reaching 2.88 on Reasoning and 3.47 on Reference---whereas No-Proxy LoRA suffers negative transfer on Reasoning across 1k--4k clips, dipping below unadapted H3-Open before finishing at 2.18, and saturates early on Reference at 3.04.
These curves confirm that fast in-domain adaptation and zero-shot cross-track transfer stem from the shared 3D structural interface rather than dataset scale.

\subsection{Compiler Efficiency and Controlled Ablations}
\label{sec:exp_ablation}

\paragraph{Structured Proxy Compiler Reduces Cost by $20.2\times$.}
Figure~\ref{fig:pareto}a decomposes the cost reduction of Stage~1 under identical API pricing.
Asking an unconstrained coding agent to reconstruct an entire 3D scene requires an average of 58.0 API requests and 2.68M tokens at \$5.65 per clip, making benchmark-scale evaluation or dataset curation prohibitive.
Restricting the program to edit-local structural deltas cuts requests to 27.3 and reduces cost by $3.2\times$ to \$1.77 per clip.
Adding our full Edit-Local Proxy Compiler further shrinks average workload to 4.98 requests and 68.5k tokens, reaching \$0.280 per clip across OmniEdit-Bench for a $20.2\times$ reduction.
Crucially, 58.7\% of tasks pass visual verification on the first attempt with zero repairs, and targeted diff-patch repairs lift the pass rate to 88.4\% within two rounds and 92.9\% within four rounds for only +\$0.063 per clip (Figure~\ref{fig:pareto}b).
Moreover, because it relies strictly on standard multimodal code generation and visual inspection without model-specific tuning, alternative planners such as Claude Opus 5.5 swap in directly, achieving a 96.7\% pass rate within four repairs at \$0.465 per clip.

\paragraph{Proxy Adaptation and Edit-Local Scope.}
Table~\ref{tab:ablation}(a) ablates 3D proxy conditioning and LoRA adaptation in a $2 \times 2$ design.
Feeding 3D proxies to unadapted H3-Open without training adds only +0.15 overall while lowering Spatial and leaving zero-shot Reasoning unchanged, confirming that an unadapted generator cannot reliably convert 3D proxy cues into accurate edits.
Lightweight LoRA adaptation unlocks the full 27.2\% gain over H3-Open, beating training-free proxy conditioning by +0.57 overall and demonstrating strong synergy between executable 3D proxies and structural rendering adaptation.
Against identical-data No-Proxy LoRA under the same official prompt enhancement, ProxyEditor still adds +0.31 overall---led by +0.70 on zero-shot Reasoning, +0.43 on zero-shot Reference, and +0.39 on Temporal---confirming structural guidance beyond prompt enhancement alone.
In Table~\ref{tab:ablation}(b), edit-local proxies cut cost $20.2\times$ from \$5.65 to \$0.28 per clip, match full-scene proxies within 0.03 overall, and exceed them by +0.55 on zero-shot Reasoning, as omitting static scenery focuses planning on active geometry and causal interactions.

\paragraph{Cross-Planner and Cross-Backbone Decoupling.}
Table~\ref{tab:ablation}(c) evaluates planner independence by keeping our Kimi-trained Stage~2 LoRA frozen and swapping Stage~1 at inference to Claude Opus 5.5 \citep{anthropic2026opus55}.
This zero-retraining swap incurs no overall degradation and improves zero-shot Reference by +0.26, showing that Stage~2 learns a planner-agnostic 3D interface rather than overfitting to one coding agent.
Table~\ref{tab:ablation}(d) tests backbone transfer on the dual-expert MoE architecture Wan2.2-VACE-Fun-A14B \citep{wan2025wan,jiang2025vace}, where the high-noise expert consumes the 3D proxy during early denoising while the low-noise expert refines detail without it (Appendix~\ref{app:implementation}).
Adapted solely on the same ProxyTemp-5K temporal corpus, ProxyEditor lifts Wan2.2-VACE from 1.17 to 2.02 overall ($1.72\times$) with gains on every track, more than doubling in-domain Temporal and substantially boosting zero-shot Reference and Spatial.
Under identical supervision, it also outperforms Wan2.2-VACE No-Proxy LoRA across all four tracks at 2.02 vs.\ 1.82 (details in Appendix~\ref{app:extended_ablations}).
These results confirm clean modularity across both Stage~1 planners and Stage~2 video backbones.

\begin{table}[t]
  \centering
  \caption{\textbf{Controlled conditioning-schedule ablation on OmniEdit-Bench.}
  Both schedules share identical Stage~1 proxies, training data, and backbone.}
  \label{tab:schedule}
  \footnotesize
  \setlength{\tabcolsep}{0pt}
  \begin{tabular*}{\linewidth}{@{\extracolsep{\fill}}l c cccc@{}}
    \toprule
    \textbf{Proxy Schedule} & \textbf{Overall} & \textbf{Acc.} & \textbf{Pres.} & \textbf{Real.} & \textbf{Cons.} \\
    \midrule
    Full-Step (20/20) & \textbf{3.38} & \textbf{3.74} & 3.96 & 3.61 & 4.01 \\
    \textbf{Early-Step (5/20, Ours)} & 3.34 & 3.65 & \textbf{4.15} & \textbf{3.76} & \textbf{4.16} \\
    \bottomrule
  \end{tabular*}
\end{table}

\paragraph{Early-Step Conditioning Schedule.}
Table~\ref{tab:schedule} ablates early-step conditioning (Equation~\eqref{eq:early_step}) against conditioning across all 20 denoising steps.
Overall scores are closely matched (3.34 vs.\ 3.38), with early-step conditioning winning all three zero-shot tracks while trailing only on in-domain Temporal edits.
Removing the proxy after five steps improves all three visual fidelity metrics---Preservation, Realism, and Consistency---confirming that late-step proxy conditioning impedes detail refinement and source preservation.

\begin{table}[t]
  \centering
  \caption{\textbf{Training-free 3D proxies on Seedance 2.5.}}
  \label{tab:sd25_tf}
  \footnotesize
  \setlength{\tabcolsep}{0pt}
  \begin{tabular*}{\linewidth}{@{\extracolsep{\fill}}l c cccc@{}}
    \toprule
    \textbf{Variant} & \textbf{Overall} & \textbf{Acc.} & \textbf{Pres.} & \textbf{Real.} & \textbf{Cons.} \\
    \midrule
    Seedance 2.5 & 2.57 & 2.72 & \textbf{4.39} & \textbf{4.28} & \textbf{4.64} \\
    \textbf{Seedance 2.5 + Proxy} & \textbf{2.67} & \textbf{2.89} & 4.27 & 3.90 & 4.37 \\
    \bottomrule
  \end{tabular*}
\end{table}

\paragraph{Training-Free Proxies on a Commercial Editor.}
Table~\ref{tab:sd25_tf} evaluates training-free 3D proxy conditioning on Seedance 2.5, as it supports 30\,s combined video inputs whereas H3-Proprietary and Wan 3.0 cap total input at 15\,s (details in Appendix~\ref{app:extended_ablations}).
Edit-local proxies lift instruction Accuracy, yet without proxy adaptation and early-step conditioning they degrade Preservation, Realism, and Consistency, limiting the Overall gain from 2.57 to 2.67 and leaving it well behind ProxyEditor on the matched subset.
These results confirm both parts of our design: edit-local 3D proxies provide transferable structural guidance even out of the box, while lightweight proxy adaptation and early-step conditioning are essential to realize high-fidelity gains.

\section{Conclusion}
\label{sec:conclusion}

We presented ProxyEditor, a factorized video editing framework that decouples open-world spatio-temporal planning from rendering via edit-local executable 3D proxies, cutting proxy synthesis cost by over $20\times$.
Trained solely on ProxyTemp-5K, a lightweight adapter turns an open-weight backbone into a task-agnostic structural renderer that transfers zero-shot across unseen tracks and generalizes cleanly across both Stage~1 planners and Stage~2 backbones.
Without multi-track supervision, ProxyEditor surpasses commercial editors on OmniEdit-Bench and PhyCoVE while remaining competitive with leading closed-source systems on CoVEBench.
Future work includes bypassing 3D proxies for appearance-only edits (Appendix~\ref{app:boundary}) and distilling Stage~1 for lower-latency execution.

\section*{Impact Statement}
This work advances controllable, source-grounded video editing using open-weight video foundation models and executable 3D structural proxies.
Lowering the data and compute barrier required for physically grounded video editing can benefit creative production, educational animation, and visual simulation workflows.
At the same time, realistic video manipulation carries potential dual-use risks regarding deceptive media and provenance ambiguity.
We advocate pairing high-fidelity video editors with invisible watermarking, content provenance credentials, and transparent disclosure of synthetic edits in real-world deployments.

\bibliography{main}
\bibliographystyle{icml2027}

\newpage
\appendix
\onecolumn
\section{Related Work}
\label{sec:related_work}

\paragraph{Instruction-Guided Video Editing.}
Built atop latent diffusion \citep{ho2020ddpm,rombach2022latent} and rectified flow matching \citep{lipman2023flowmatching}, early video editors avoided paired video training via one-shot tuning \citep{wu2023tuneavideo}, cross-frame attention propagation \citep{qi2023fatezero,geyer2024tokenflow,cong2024flatten,kara2024rave}, canonical deformation fields \citep{ouyang2024codef}, keyframe lifting \citep{ku2024anyv2v}, or inversion-free probability flows \citep{kulikov2025flowedit}.
While effective for style and local attribute edits, relying on source-frame attention limits trajectory, contact, and causal changes.
Recent 2D keyframe-proxy editors further decouple editing into sparse image editing and video interpolation---such as NovaEdit \citep{pan2026nova} via pair-free degradation simulation and AVE \citep{wang2026ave} via multi-turn image editing with multi-anchor I2V---yet sparse 2D pixel anchors lack continuous 3D trajectories and causal intermediate states while frame-wise repainting drift harms preservation and temporal consistency.
Subsequent methods follow \citet{brooks2023instructpix2pix}, \citet{esser2023gen1}, and \citet{mou2024revideo} by training unified architectures such as VACE \citep{jiang2025vace}, VideoCoF \citep{yang2026videocof}, Kiwi-Edit \citep{lin2026kiwiedit}, and JoyAI-Video-Edit \citep{xiao2026joyai} on million-scale paired corpora including InsViE-1M \citep{wu2025insvie}, Se{\~n}orita-2M \citep{zi2025senorita}, OpenVE-3M \citep{he2025openve}, and Ditto-1M \citep{bai2026ditto}.
In parallel, frontier video foundation models such as MiniMax-H3 \citep{minimax2026h3}, Wan \citep{wan2025wan}, Seedance \citep{bytedance2025seedance1,bytedance2025seedance15,bytedance2026seedance2}, and Kling \citep{kling2025omni} natively integrate instruction-guided editing, yet recent benchmarks including OmniEdit-Bench \citep{miao2026omniedit}, PhyCoVE \citep{yue2026phycove}, and CoVEBench \citep{wu2026covebench} reveal persistent gaps on complex temporal, physical, and compositional edits.
Rather than entangling planning and pixel synthesis in monolithic weights, ProxyEditor offloads planning to edit-local 3D proxies and learns structural rendering via lightweight LoRA \citep{hu2022lora} on ProxyTemp-5K.

\paragraph{3D- and Physics-Guided Video Synthesis and Editing.}
Beyond spatial and camera adapters \citep{zhang2023controlnet,wang2023videocomposer,wang2024motionctrl,he2025cameractrl}, recent 3D-informed generators condition on rendered point-cloud caches, camera reprojections, human meshes, or rigid-body simulations \citep{ren2025gen3c,yu2025trajectorycrafter,bai2025recammaster,cao2025uni3c,liu2024physgen}.
For video editing, Shape-for-Motion \citep{liu2025shapeformotion} lifts an object into a manipulable 3D mesh proxy and VideoPhysEdit \citep{yue2026videophysedit} reconstructs rigid-body physical scenes for counterfactual edits.
Because these proxies depend on geometry extracted from existing frames or fixed physical templates, they struggle with open-ended temporal choreography, causal reasoning, or reference transfers, whereas ProxyEditor synthesizes edit-local 3D programs on demand directly from free-form instructions.

\paragraph{Code-to-Video and 3D Proxy Generation.}
Building on visual programming \citep{gupta2023visprog,suris2023vipergpt,lin2024videodirectorgpt} and 3D scene-coding agents \citep{yang2024holodeck,hu2024scenecraft,huang2024blenderalchemy,zhang2025scenelanguage,wang2026codeasworld,ye2026code4scene,wang20263dcodeedit,guo2026blenderforge}, recent code-to-video works pair executable 3D previews with video generation \citep{chen2026code2video,chen2026compass,sensenova2026code2video,liang2026codevideomodel,li2026videococo,fang2026coder,wang2026videocoder,zheng2026vibevideoagent,ji2026codadavinci}.
These approaches and related white-model frameworks \citep{chen2026dar,zhang2026spatialcrafter,zhou2026proxyup} predominantly build full 3D scenes or animated blockouts from scratch for text- or image-to-video generation and often keep the renderer frozen, incurring high synthesis cost and appearance leakage \citep{hou2026worlddraft,tang2026proxygenbench}.
ProxyEditor differs in three ways: it targets source-grounded editing with compact \emph{edit-local} 3D proxies, cuts compilation cost over $20\times$ via a structured compiler, and lightly adapts the generator under early-step proxy conditioning \citep{liang2026codevideomodel} for zero-shot cross-track rendering.

\section{Implementation Details and Proxy Compiler Specification}
\label{app:implementation}

This section documents the training, inference, and baseline setup, the Edit-Local Proxy Compiler protocol and deterministic guardrails, and the ProxyTemp-5K offline curation pipeline.

\subsection{Training, Inference, and Baseline Setup}
\label{app:hyperparams}

Table~\ref{tab:hyperparams} lists the Stage~2 training and inference settings shared by ProxyEditor and the matched No-Proxy LoRA baseline.
Both adapters fine-tune the same frozen open-weight MiniMax-H3 (INT8) backbone on ProxyTemp-5K under identical optimization, resolution, and frame-alignment settings, differing only in whether the edit-local 3D proxy $P$ is provided.

\begin{table}[ht]
  \centering
  \caption{\textbf{Stage~2 training and inference hyperparameters for ProxyEditor and No-Proxy LoRA.}
  All architectural and optimization parameters are held strictly identical between the two LoRA models. Only the edit-local proxy conditioning stream $P$ differs.}
  \label{tab:hyperparams}
  \small
  \begin{tabular}{@{}ll@{}}
    \toprule
    \textbf{Component} & \textbf{Setting} \\
    \midrule
    Frozen backbone & Open-weight MiniMax-H3 (INT8, quantized DiT) \\
    Prompt enhancement & Official MiniMax-H3 prompt-enhancement tool powered by Gemini-3.1-Pro (all open-weight H3 variants) \\
    Adapter architecture & LoRA, rank $r = 32$, $\alpha = 32$, 208 linear layers (\texttt{qkv}, \texttt{out}, \texttt{fc1}, \texttt{fc2}) \\
    Precision & FP32 LoRA parameters, BF16 forward/backward compute \\
    Training dataset & ProxyTemp-5K: 5,352 temporal edits (0 Spatial/Reasoning/Reference) \\
    Optimizer & AdamW, learning rate $1 \times 10^{-4}$, weight decay $0.01$, gradient norm clip $1.0$ \\
    Schedule & 1 epoch = 223 steps, effective batch size 24 (24 GPUs, micro-batch 1) \\
    Video / audio resolution & $960 \times 544$, 24 FPS, valid $17n + 5$ frame length (max 243 frames) \\
    Flow schedule & Shifted rectified flow, video shift $s = 12.0$, audio shift $s_a = 3.0$, $T = 20$ Euler steps \\
    Training CFG loss & Stop-gradient unconditional mixing, $\gamma = 4.0$, audio loss weight $1.0$ \\
    Reference augmentation & Anchor noise $\tilde{z}_{\mathrm{ref}} = 0.999 \, z_{\mathrm{ref}} + 0.001 \, \eta$ \\
    Default proxy routing & Early-step conditioning ($\sigma_{\mathrm{cut}} = \sigma_5 = 0.972973$, top 5 of 20 shifted steps) \\
    \bottomrule
  \end{tabular}
\end{table}

\paragraph{Adapter Scope and Training Objective.}
We freeze the open-weight MiniMax-H3 (INT8) video-audio DiT weights $\theta$ and attach a rank-32, $\alpha = 32$ LoRA adapter $\Delta\theta$ \citep{hu2022lora} to 208 attention and MLP linear projections (\texttt{qkv}, \texttt{out}, \texttt{fc1}, \texttt{fc2}), denoting the adapted weights by $\phi = \theta + \Delta\theta$.
Following the backbone's native classifier-free guidance (CFG) training convention with conditioning stream $C(\sigma)$ from Equation~\eqref{eq:early_step}, the predicted video velocity combines conditional and stop-gradient unconditional branches with guidance scale $\gamma = 4.0$,
\begin{equation}
  \hat{v}_{\phi}(z_\sigma, \sigma, C(\sigma))
  = \frac{1}{\gamma} v_{\phi}(z_\sigma, \sigma, C(\sigma))
  + \frac{\gamma - 1}{\gamma} \operatorname{sg}\!\left[v_{\phi}(z_\sigma, \sigma, \varnothing)\right],
  \label{eq:cfg_pred}
\end{equation}
where $\operatorname{sg}[\cdot]$ denotes the stop-gradient operator and $\varnothing$ denotes null conditioning, with an analogous prediction $\hat{v}_{a, \phi}$ for the synchronized audio latent $z_{a, \sigma_a}$ under shift $s_a = 3.0$.
Training minimizes the shifted flow-matching objective jointly over video and synchronized audio latents,
\begin{equation}
  \mathcal{L}(\Delta\theta)
  = \mathbb{E}\Big[
    w(\sigma) \left\| \hat{v}_{\phi} - (\epsilon - z_0) \right\|_2^2
    + w_a(\sigma_a) \left\| \hat{v}_{a, \phi} - (\epsilon_a - z_{a,0}) \right\|_2^2
  \Big],
  \label{eq:flow_loss}
\end{equation}
where $z_{a,0}$ is the clean audio latent, $\epsilon, \epsilon_a \sim \mathcal{N}(0, I)$, and $w(\sigma), w_a(\sigma_a)$ are the backbone's native noise-schedule loss weights with unit relative audio weight.
Following the backbone's reference-conditioning protocol, visual reference latents $z_{\mathrm{ref}}$ receive mild anchor noise augmentation $\tilde{z}_{\mathrm{ref}} = \alpha_{\mathrm{aug}} z_{\mathrm{ref}} + (1 - \alpha_{\mathrm{aug}})\eta$ with $\alpha_{\mathrm{aug}} = 0.999$ and $\eta \sim \mathcal{N}(0, I)$ to prevent brittle identity copying.
At inference time, Stage~2 keeps the backbone architecture and 20-step shifted Euler schedule unchanged, injecting the 3D proxy only during the first five steps and running proxy-free denoising across the remaining 15 steps.

\paragraph{Cross-Backbone Adaptation (Wan2.2-VACE-Fun-A14B).}
To test backbone generality beyond MiniMax-H3 (Table~\ref{tab:ablation}d), we apply the same ProxyTemp-5K corpus and Edit-Local Proxy Compiler outputs to the dual-expert MoE backbone Wan2.2-VACE-Fun-A14B \citep{wan2025wan,jiang2025vace}.
Its native high-/low-noise expert boundary at $\sigma = 0.875$ (shift $s = 5.0$, 40 steps at $832 \times 480$, 16 FPS, up to 81 frames) naturally implements early-step conditioning: the high-noise expert (steps 1--17) conditions on both $V_{\mathrm{src}}$ and $P$ via VACE's reactive and inactive streams, whereas the low-noise expert (steps 18--40) drops $P$ and refines appearance from $V_{\mathrm{src}}$ alone.
We attach rank-32 ($\alpha = 32$) FP32 LoRA adapters to all attention, MLP, and VACE projection layers of both experts (187M trainable parameters per expert) and train each within its native noise band using the optimization schedule in Table~\ref{tab:hyperparams} with 10\% text CFG dropout.
All Wan2.2-VACE variants use matched Gemini-3.1-Pro prompt enhancement and follow the standard OmniEdit-Bench evaluation protocol (full results in Appendix~\ref{app:extended_ablations}).

\paragraph{2D Keyframe-Proxy Baselines: NovaEdit and AVE (H3-Open).}
To compare against 2D keyframe-proxy editors on OmniEdit-Bench (Table~\ref{tab:main}), we generate multi-turn edited 2D keyframes from source clips, editing instructions, and optional reference images using Gemini's image editor following AVE's protocol \citep{wang2026ave}.
For \textbf{NovaEdit} \citep{pan2026nova}, we run the official open-source inference pipeline atop Wan2.1-Fun-1.3B-InP conditioned on the edited 2D keyframe cue.
For \textbf{AVE (H3-Open)}, we inject the edited first and last 2D keyframes directly into the unadapted MiniMax-H3 (INT8) backbone via its native first/last-frame guidance mode without additional training, isolating the difference between sparse 2D keyframes and edit-local 3D proxies on the same generator.

\subsection{Structured Proxy Compiler Protocol}
\label{app:compiler_protocol}

Stage~1 orchestrates multimodal coding agents through our Edit-Local Proxy Compiler, a structured four-stage pipeline designed to minimize token overhead and enforce edit-local geometric scope.

\paragraph{Screen-Space Coordinate Grounding.}
Before planning, the compiler extracts evenly spaced keyframes from $V_{\mathrm{src}}$ at $960 \times 544$ resolution, overlays calibrated horizontal and vertical coordinate rulers, and lets the planner request additional frames on demand.
When optional reference media $R$ is provided, it is attached alongside the ruler-annotated source strip.
Providing explicit screen-space coordinates allows the coding agent to place 3D actors and contact anchors accurately on the first attempt rather than iterating blindly over camera projection errors.

\paragraph{Reusable 3D Runtime Modules and Scope Auditing.}
Rather than asking the agent to write low-level geometry helpers from scratch on every clip, the compiler provides reusable Three.js utilities for articulated rigs, keyframed motion timelines, curved surfaces, and depth-of-field optics, alongside a deterministic headless rendering runtime.
Every rendered object must sit over a uniform neutral backdrop and be tagged with its frozen plan object ID.
Automated deterministic checks (Table~\ref{tab:guardrails}) reject scripts that fail syntax checks, violate out-of-order seek determinism, exceed frame or resolution bounds, omit admitted plan objects, or instantiate untagged background geometry.

\paragraph{Paired Event-Frame Verification and Diff-Patch Repair.}
For every compiled proxy $P$, the compiler renders a paired contact sheet aligning keyframes of $V_{\mathrm{src}}$ and $P$ at the timestamps specified in the JSON edit plan, plus up to three native-pixel zoomed crops targeting fine contact or deformation regions.
A read-only visual verifier checks spatial alignment, motion timing, physical contact, and instruction fidelity.
When a check fails, the compiler returns a concise diagnosis alongside previously passing checks to preserve, prompting the agent to submit exact diff patches targeting only the faulty parameters or geometry blocks for up to four repair rounds.
Complete stage prompt templates and deterministic runtime guardrails (Table~\ref{tab:guardrails}) will be released in our public code repository.

\begin{table}[t]
  \centering
  \caption{\textbf{Deterministic guardrails in the Edit-Local Proxy Compiler.}
  All checks run deterministically in Python, Node.js, and Playwright with zero model calls, returning structured diagnostics to the coding agent before visual verification.}
  \label{tab:guardrails}
  \footnotesize
  \setlength{\tabcolsep}{6pt}
  \begin{tabular}{@{}p{1.25in} p{1.45in} p{3.70in}@{}}
    \toprule
    \textbf{Stage} & \textbf{Guardrail} & \textbf{Deterministic Rule Enforced} \\
    \midrule
    Stage~1: Plan & Schema \& scope admission & Validates required plan fields, unique object IDs, grounded instruction excerpts, a non-empty exclusion list, 1--4 alignment checks ($\le 6$ frames), and at most 3 extra-frame requests. \\
    \addlinespace[3pt]
    Stage~2: Compile \& Render & Syntax, sandbox \& WebGL audit & Enforces ES-module syntax, isolated headless Chromium rendering with external URLs blocked, byte-identical out-of-order seek determinism, and per-draw-call WebGL auditing ensuring every visible mesh is flat-shaded, tagged, and admitted by the frozen plan. \\
    \addlinespace[3pt]
    Stage~3: Verify & Review JSON contract & Requires a valid JSON verdict covering every planned check ID exactly once with frame-cited observations, a scope-issue flag, and a scene-integrity verdict. \\
    \addlinespace[3pt]
    Stage~4: Repair & Diff-patch \& budget cap & Applies sequential exact-substring patches only on unique matches, protects previously passing checks, and caps repairs at four rounds. \\
    \bottomrule
  \end{tabular}
\end{table}

\begin{figure}[ht]
  \centering
  \includegraphics[width=\textwidth]{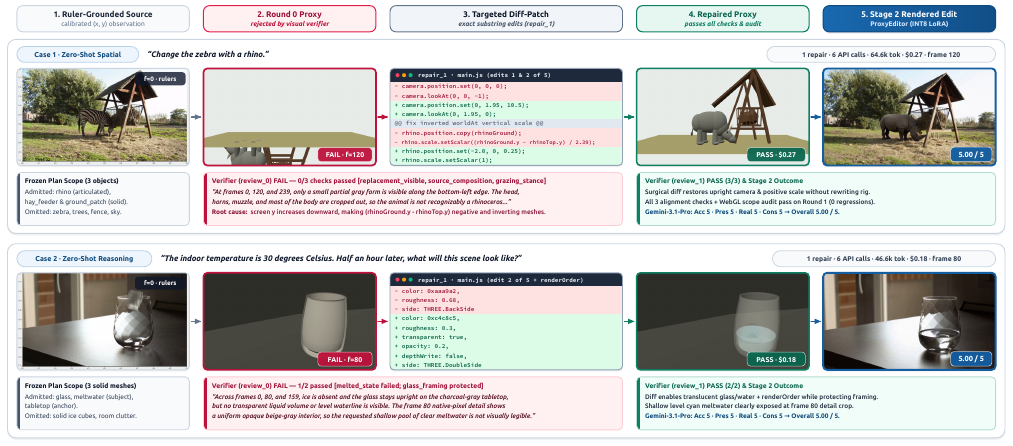}
  \caption{\textbf{End-to-end Edit-Local Proxy Compiler walkthrough on two zero-shot multi-repair OmniEdit-Bench clips.}
  From left to right: (1)~ruler-grounded source observation establishing the minimal three-object scope, (2)~Round~0 proxy rejected by the paired visual verifier with concise diagnostics, (3)~targeted search-and-replace diff patches applied without full-script rewrites, (4)~repaired Round~1 proxy passing all planned alignment checks and WebGL scope auditing, and (5)~Stage~2 ProxyEditor rendered edit scoring 5.00/5 across all four Gemini-3.1-Pro dimensions at \$0.27 (Spatial) and \$0.18 (Reasoning) total compiler cost.}
  \label{fig:compiler_trace}
\end{figure}

\paragraph{Illustrative Multi-Repair Walkthrough.}
Figure~\ref{fig:compiler_trace} illustrates two zero-shot multi-repair compilations from OmniEdit-Bench without full-script rewrites.
In the Spatial object-replacement example (top), an inverted screen-space scale hides the rhino below the ground plane on Round~0, and five targeted substring patches correct the camera and scale while leaving the articulated rig untouched.
In the Reasoning ice-melting example (bottom), an opaque glass shader hides the interior meltwater on Round~0, and five targeted patches switch the materials to translucent rendering while preserving framing and geometry.
Both clips pass all visual checks on Round~1 at \$0.27 and \$0.18 total compiler cost, enabling Stage~2 to render clean photorealistic edits.

\subsection{ProxyTemp-5K Offline Curation Pipeline}
\label{app:curation}

\begin{figure}[ht]
  \centering
  \includegraphics[width=\textwidth]{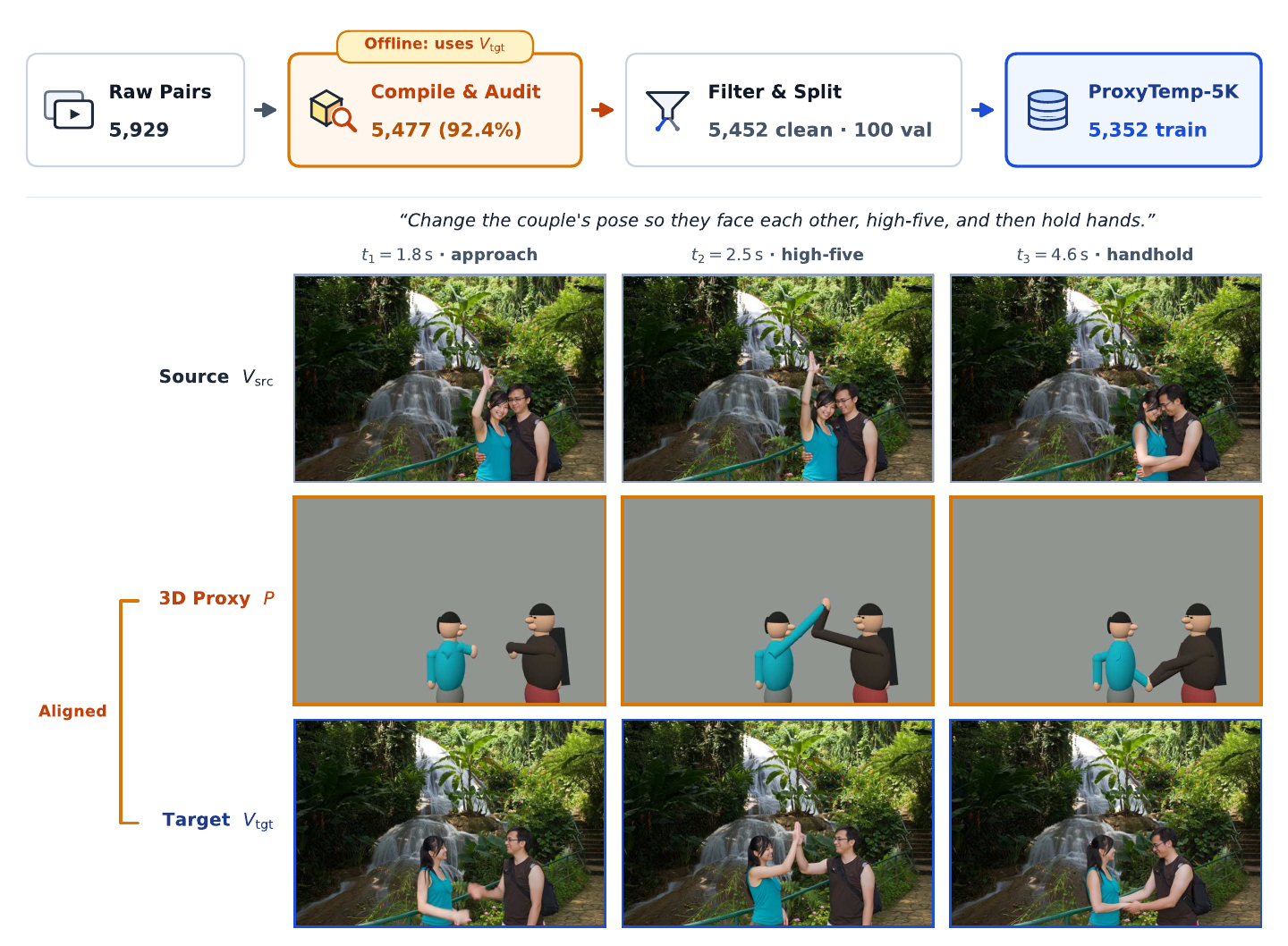}
  \caption{\textbf{ProxyTemp-5K offline target-aligned curation pipeline.}
  \textbf{Top}: Offline curation pipeline filtering 5,929 in-house temporal pairs down to 5,352 training tuples plus 100 hash-disjoint validation clips, disjoint from all evaluation benchmarks.
  During offline curation only (amber stage), the compiler and VLM verifier observe ground-truth $V_{\mathrm{tgt}}$ keyframes so $P$ supervises exact target geometry and timing.
  At test time, Stage~1 receives strictly $(V_{\mathrm{src}}, c, R)$ with zero target access.
  \textbf{Bottom}: Synchronized training triplet (Multi-Stage Transition) illustrating how the edit-local 3D proxy $P$ omits static waterfall scenery while locking directly onto $V_{\mathrm{tgt}}$ across approach ($t_1$), high-five ($t_2$), and handhold ($t_3$).}
  \label{fig:curation_pipeline}
\end{figure}

To train Stage~2 as a task-agnostic structural renderer without multi-track editing supervision, we curate \textbf{ProxyTemp-5K} exclusively from an in-house paired temporal video-editing corpus spanning diverse temporal editing categories, disjoint from all evaluation benchmarks and containing zero Spatial, Reasoning, or Reference pairs.
Figure~\ref{fig:curation_pipeline} summarizes the end-to-end offline curation pipeline and a representative synchronized training triplet.

\paragraph{Filtering Pipeline, Prompt Pairing, and Leak-Free Split.}
Starting from 5,929 in-house temporal editing pairs, our offline pipeline applies three filtering stages (Figure~\ref{fig:curation_pipeline}):
\begin{enumerate}
  \item \textbf{Target-aligned proxy compilation and verification.}
  Using Kimi K3.1 Pro, candidate proxies must pass deterministic scope auditing and VLM target verification within four repair rounds (92.4\% pass rate).
  Clips that exceed the repair budget, time out, or trigger content restrictions are discarded.

  \item \textbf{Structural prompt pairing and dataset hygiene.}
  Each verified proxy is paired with a structural rendering prompt $\tilde{c}$ generated by MiniMax-H3's official Gemini-3.1-Pro enhancer from $(V_{\mathrm{src}}, P, c)$ alone, without exposing $V_{\mathrm{tgt}}$.
  Clips with formatting errors, safety flags, or mismatched source and target frame counts are removed, and remaining clips are standardized to the Stage~2 format in Table~\ref{tab:hyperparams}.

  \item \textbf{Hash-grouped leak-free split.}
  Clips sharing any source or target video hash are grouped atomically before partitioning so no footage crosses the train/validation boundary, yielding \textbf{5,352} training tuples $(V_{\mathrm{src}}, P, V_{\mathrm{tgt}}, \tilde{c})$ and \textbf{100} held-out validation clips.
\end{enumerate}

\section{Additional Evaluation Details, User Study, and External Benchmarks}
\label{app:robustness}

This section provides per-track OmniEdit-Bench sub-metrics, extended cross-backbone and commercial ablations, fine-grained category boundary diagnosis, an independent cross-family VLM evaluation with GPT-6.2-Sol, a blind human preference study, and complete zero-shot analyses on PhyCoVE \citep{yue2026phycove} and CoVEBench \citep{wu2026covebench}.

\subsection{OmniEdit-Bench Per-Track Sub-Metric Breakdown}
\label{app:submetrics}

Table~\ref{tab:submetrics} breaks down the OmniEdit-Bench Gemini-3.1-Pro scores into Overall quality alongside Accuracy, Preservation, Realism, and Consistency across the full benchmark and each visual track.
Among all baselines, ProxyEditor achieves the highest Accuracy overall and on every individual track.

Two patterns clarify the interaction between Accuracy and the three visual-quality sub-metrics.
First, raw Preservation, Realism, and Consistency exhibit a strong copy-source effect whenever an editor leaves the source video largely unchanged.
In Table~\ref{tab:submetrics}, Seedance 2.5 and unadapted H3-Open record the two lowest Overall and Accuracy scores yet rank highest on raw Preservation and Consistency, most starkly on Temporal edits where H3-Open scores only 1.41 on Accuracy while retaining 4.42 Preservation and 4.55 Consistency.
This inflation is precisely why OmniEdit-Bench gates its primary Overall score on Accuracy.

Second, separating non-temporal and temporal tracks isolates where visual-quality trade-offs arise.
Across the three zero-shot non-temporal tracks combined, ProxyEditor outperforms identical-data No-Proxy LoRA on all four dimensions simultaneously, winning all four metrics on both Spatial and Reference and improving Accuracy, Realism, and Consistency on Reasoning.
The small aggregate gap below No-Proxy LoRA on Preservation, Realism, and Consistency arises solely on Temporal edits, where ProxyEditor executes far more large-motion changes (Temporal Accuracy 2.88 vs.\ 2.34), making artifact-free rendering inherently harder than leaving the source video nearly unchanged.

\begin{table}[ht]
  \centering
  \caption{\textbf{Per-track sub-metric breakdown on OmniEdit-Bench.}
  Scores report Overall quality alongside Accuracy (Acc.), Preservation (Pres.), Realism (Real.), and Consistency (Cons.) across all tracks and each visual track.
  Bold marks the highest score per column within each track.}
  \label{tab:submetrics}
  \footnotesize
  \setlength{\tabcolsep}{7pt}
  \begin{tabular}{@{}l l c cccc@{}}
    \toprule
    \textbf{Track} & \textbf{Method} & \textbf{Overall} & \textbf{Acc.} & \textbf{Pres.} & \textbf{Real.} & \textbf{Cons.} \\
    \midrule
    \multirow{6}{*}{All Tracks}
      & Seedance 2.5 & 2.56 & 2.72 & \textbf{4.38} & \textbf{4.26} & \textbf{4.59} \\
      & Wan 3.0 & 3.02 & 3.24 & 4.13 & 4.07 & 4.28 \\
      & H3-Proprietary & 3.06 & 3.30 & 4.18 & 4.11 & 4.39 \\
      & H3-Open (INT8) & 2.62 & 2.82 & 4.31 & 4.10 & 4.40 \\
      & No-Proxy LoRA & 3.03 & 3.31 & 4.19 & 3.85 & 4.20 \\
      & \textbf{ProxyEditor (Ours)} & \textbf{3.34} & \textbf{3.65} & 4.15 & 3.76 & 4.16 \\
    \midrule
    \multirow{6}{*}{Spatial}
      & Seedance 2.5 & 3.72 & 3.87 & \textbf{4.49} & 4.21 & \textbf{4.62} \\
      & Wan 3.0 & \textbf{4.09} & 4.29 & 4.44 & \textbf{4.30} & 4.50 \\
      & H3-Proprietary & 3.94 & 4.17 & 4.32 & 4.21 & 4.50 \\
      & H3-Open (INT8) & 3.76 & 4.00 & 4.37 & 4.13 & 4.49 \\
      & No-Proxy LoRA & 3.95 & 4.28 & 4.19 & 3.92 & 4.31 \\
      & \textbf{ProxyEditor (Ours)} & 4.03 & \textbf{4.30} & 4.30 & 4.07 & 4.40 \\
    \midrule
    \multirow{6}{*}{Temporal}
      & Seedance 2.5 & 1.31 & 1.38 & 4.29 & \textbf{4.41} & \textbf{4.62} \\
      & Wan 3.0 & 2.09 & 2.29 & 4.12 & 4.11 & 4.30 \\
      & H3-Proprietary & 2.00 & 2.25 & 3.99 & 4.04 & 4.26 \\
      & H3-Open (INT8) & 1.30 & 1.41 & \textbf{4.42} & 4.37 & 4.55 \\
      & No-Proxy LoRA & 2.12 & 2.34 & 4.27 & 3.98 & 4.24 \\
      & \textbf{ProxyEditor (Ours)} & \textbf{2.51} & \textbf{2.88} & 3.93 & 3.41 & 3.83 \\
    \midrule
    \multirow{6}{*}{Reasoning}
      & Seedance 2.5 & 1.60 & 2.18 & \textbf{4.60} & 4.07 & 4.36 \\
      & Wan 3.0 & 1.67 & 1.94 & 3.92 & 3.74 & 3.70 \\
      & H3-Proprietary & 2.50 & 2.76 & 4.03 & \textbf{4.16} & \textbf{4.37} \\
      & H3-Open (INT8) & 1.98 & 2.26 & 3.92 & 3.60 & 3.82 \\
      & No-Proxy LoRA & 2.18 & 2.46 & 3.98 & 3.40 & 3.56 \\
      & \textbf{ProxyEditor (Ours)} & \textbf{2.88} & \textbf{3.18} & 3.90 & 3.56 & 3.92 \\
    \midrule
    \multirow{6}{*}{Reference}
      & Seedance 2.5 & 2.63 & 2.80 & 4.25 & \textbf{4.21} & \textbf{4.59} \\
      & Wan 3.0 & 3.00 & 3.35 & 3.34 & 3.43 & 3.95 \\
      & H3-Proprietary & 3.37 & 3.58 & \textbf{4.31} & 4.00 & 4.39 \\
      & H3-Open (INT8) & 2.77 & 2.99 & 4.21 & 3.89 & 4.26 \\
      & No-Proxy LoRA & 3.04 & 3.32 & 4.16 & 3.75 & 4.17 \\
      & \textbf{ProxyEditor (Ours)} & \textbf{3.47} & \textbf{3.78} & 4.27 & 3.82 & 4.29 \\
    \bottomrule
  \end{tabular}
\end{table}

\paragraph{Ablation and 2D-Proxy Sub-Metric Summary.}
On the matched scope-ablation subset, Edit-Local proxies match Full-Scene Accuracy (3.66 vs.\ 3.68) and Preservation (4.13 vs.\ 4.14) while improving Consistency (+0.12) and Realism (+0.08).
Swapping Stage~1 from Kimi K3.1 Pro to Claude Opus 5.5 without retraining likewise preserves all four dimensions within 0.07 points.
Among 2D keyframe-proxy baselines, official NovaEdit rarely executes complex edits (Accuracy 1.36, Overall 1.18), whereas AVE (H3-Open) lifts Accuracy to 3.42 but incurs cross-anchor drift that lowers Preservation (3.30), Realism (3.04), and Consistency (2.98) relative to ProxyEditor.

\subsection{Extended Cross-Backbone and Commercial Ablations}
\label{app:extended_ablations}

\paragraph{Cross-Backbone Sub-Metrics (Wan2.2-VACE-Fun-A14B).}
Table~\ref{tab:wan22_submetrics} reports the controlled comparison on Wan2.2-VACE-Fun-A14B across OmniEdit-Bench under matched prompt enhancement.
Adapting Wan2.2-VACE with ProxyEditor lifts Overall from 1.17 to 2.02 ($1.72\times$) with gains on every track, and outperforms identical-data No-Proxy LoRA across all four tracks (2.02 vs.\ 1.82).
Unlike MiniMax-H3, unadapted Wan2.2-VACE is a general control and inpainting backbone with weak out-of-the-box instruction following, so No-Proxy LoRA first acts as an editing-compliance switch that raises Accuracy from 1.48 to 2.37 and Overall to 1.82.
Adding edit-local 3D proxies under identical supervision delivers a further Accuracy jump to 2.69 ($+13.8\%$), led by unseen zero-shot tracks such as Spatial (2.42 vs.\ 1.96).
Because Wan2.2-VACE has weak native support for 3D proxies and lacks multi-video context concatenation, injecting the proxy through its inpainting channel lowers Preservation, yet ProxyEditor still improves Overall across every track.

\begin{table}[ht]
  \centering
  \caption{\textbf{Controlled cross-backbone evaluation on Wan2.2-VACE-Fun-A14B.}
  All variants share identical Gemini-3.1-Pro prompt enhancement, and No-Proxy LoRA and ProxyEditor share identical ProxyTemp-5K supervision and training hyperparameters.}
  \label{tab:wan22_submetrics}
  \footnotesize
  \setlength{\tabcolsep}{4.0pt}
  \begin{tabular}{@{}l c cccc cccc@{}}
    \toprule
    \textbf{Wan2.2-VACE Variant} & \textbf{Overall} & \textbf{Sp.} & \textbf{Te.} & \textbf{Re.} & \textbf{Ref.} & \textbf{Acc.} & \textbf{Pres.} & \textbf{Real.} & \textbf{Cons.} \\
    \midrule
    Unadapted (No Proxy) & 1.17 & 1.64 & 0.61 & 0.96 & 1.23 & 1.48 & \textbf{2.26} & \textbf{3.14} & \textbf{3.46} \\
    No-Proxy LoRA (ProxyTemp-5K) & 1.82 & 1.96 & 1.56 & 1.13 & 2.08 & 2.37 & 1.96 & 2.88 & 3.00 \\
    \textbf{ProxyEditor (Ours)} & \textbf{2.02} & \textbf{2.42} & \textbf{1.58} & \textbf{1.22} & \textbf{2.17} & \textbf{2.69} & 1.21 & 2.80 & 3.03 \\
    \bottomrule
  \end{tabular}
\end{table}

\paragraph{Commercial Training-Free 3D Proxy Ablation (Seedance 2.5).}
Table~\ref{tab:sd25_submetrics} reports the per-track breakdown of training-free 3D proxy conditioning on Seedance 2.5 (720p).
Edit-local 3D proxies lift Temporal (1.33 to 1.74), Reasoning (1.66 to 1.93), and Accuracy (2.72 to 2.89), whereas lacking proxy adaptation and early-step conditioning degrades Realism and Consistency and leaves Seedance 2.5 + Proxy well behind adapted open-weight ProxyEditor (2.68 vs.\ 3.31 Overall on the matched subset).
Together with the Wan2.2-VACE results above, these findings show that edit-local 3D proxies generalize across distinct video backbones, while lightweight proxy adaptation and early-step conditioning remain essential for translating structural guidance into high-fidelity edits.

\begin{table}[ht]
  \centering
  \caption{\textbf{Per-track training-free 3D proxy ablation on commercial Seedance 2.5.}
  Bold marks the higher score per column.}
  \label{tab:sd25_submetrics}
  \footnotesize
  \setlength{\tabcolsep}{4.0pt}
  \begin{tabular}{@{}l c cccc cccc@{}}
    \toprule
    \textbf{Variant} & \textbf{Overall} & \textbf{Sp.} & \textbf{Te.} & \textbf{Re.} & \textbf{Ref.} & \textbf{Acc.} & \textbf{Pres.} & \textbf{Real.} & \textbf{Cons.} \\
    \midrule
    Seedance 2.5 & 2.57 & \textbf{3.72} & 1.33 & 1.66 & \textbf{2.64} & 2.72 & \textbf{4.39} & \textbf{4.28} & \textbf{4.64} \\
    \textbf{Seedance 2.5 + Proxy} & \textbf{2.67} & 3.61 & \textbf{1.74} & \textbf{1.93} & 2.63 & \textbf{2.89} & 4.27 & 3.90 & 4.37 \\
    \bottomrule
  \end{tabular}
\end{table}

\subsection{Fine-Grained Category and Boundary Diagnosis}
\label{app:boundary}

\begin{figure}[ht]
  \centering
  \includegraphics[width=0.62\linewidth]{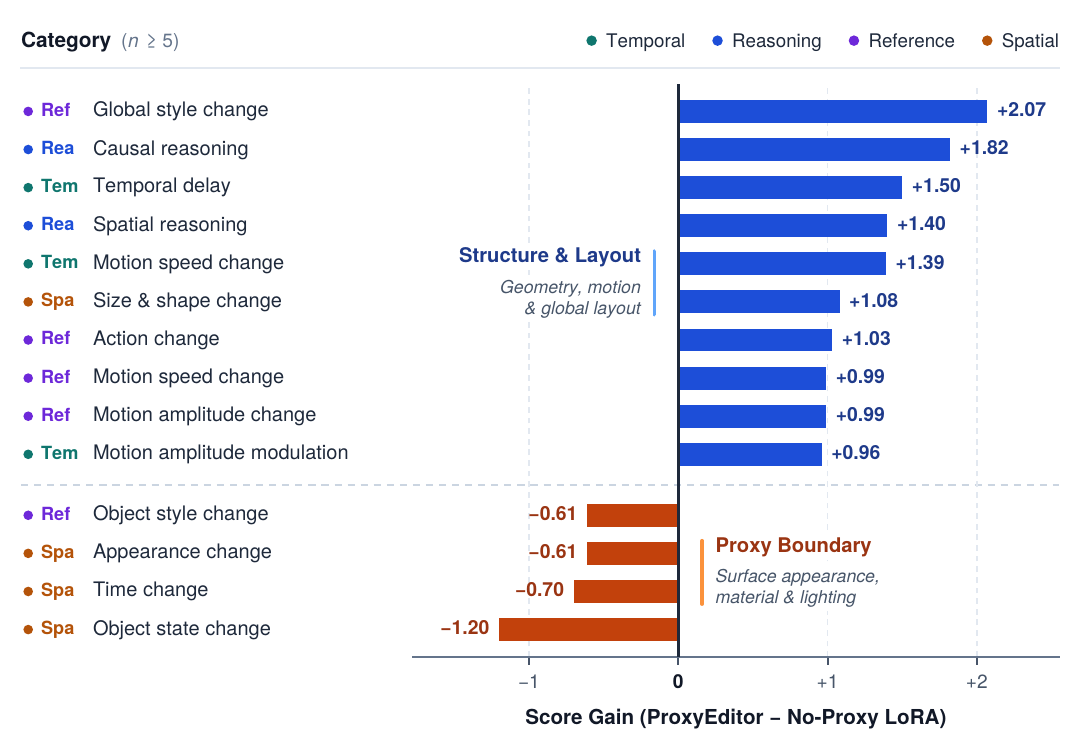}
  \caption{\textbf{ProxyEditor's gains concentrate on structure-dominated tasks, validating the structural-interface hypothesis.}
  Paired per-category score gain ($\Delta$) of ProxyEditor over identical-data No-Proxy LoRA across OmniEdit-Bench (categories with $n \ge 5$), showing the top ten positive and bottom four negative categories.}
  \label{fig:boundary}
\end{figure}

Figure~\ref{fig:boundary} ranks OmniEdit-Bench fine-grained categories ($n \ge 5$) by the paired score delta of ProxyEditor minus identical-data No-Proxy LoRA.
Every category in the top ten gains (+0.96 to +2.07) involves explicit spatial, kinematic, physical, or global layout structure that an edit-local 3D proxy encodes directly.
In particular, the largest gains arise on unseen zero-shot Reasoning and Reference tasks alongside fine-grained Temporal control, where explicit 3D trajectories, contact geometry, and layout cues resolve structural ambiguities that text-only LoRA cannot infer from instructions alone.

Conversely, the bottom four categories ($-0.61$ to $-1.20$) highlight the natural boundary of edit-local 3D proxies.
These cases are dominated by surface-appearance, material-state, or global lighting shifts where No-Proxy LoRA is already strong and minimal 3D geometry adds little new information while slightly constraining fine texture synthesis.
This dichotomy directly supports our structural-interface design and points toward lightweight instruction-level routing that invokes 3D proxies selectively when structural deltas are non-trivial.

\subsection{Cross-Family VLM Judge Robustness}
\label{app:obj_metrics}

To verify that our conclusions do not stem from single-judge bias or shared prompt-enhancement provenance, we re-evaluate the five core systems from Tables~\ref{tab:main} and~\ref{tab:ablation} with an independent frontier VLM, \textbf{GPT-6.2-Sol}, under the same OmniEdit-Bench rubric.
Each clip is scored from 12 uniformly sampled frames using only the source video, edited video, and original instruction.

\begin{table}[ht]
  \centering
  \caption{\textbf{Cross-family VLM re-evaluation on OmniEdit-Bench using GPT-6.2-Sol.}
  Scores are computed on the matched evaluation set shared across all five systems.
  The final column reports paired margins of ProxyEditor over each baseline (two-sided paired $t$-test), and bold marks the highest score per column.}
  \label{tab:robustness}
  \small
  \begin{tabular}{@{}l c cccc c@{}}
    \toprule
    \textbf{Method} & \textbf{Overall} & \textbf{Spatial} & \textbf{Temporal} & \textbf{Reasoning} & \textbf{Reference} & \textbf{ProxyEditor $\Delta$} \\
    \midrule
    H3-Open (INT8) & 2.22 & 3.22 & 1.15 & 1.61 & 2.35 & $+0.63$ ($p < 10^{-23}$) \\
    H3-Proprietary & 2.60 & 3.26 & 2.01 & 1.85 & 2.59 & $+0.25$ ($p < 10^{-4}$) \\
    No-Proxy LoRA & 2.60 & 3.41 & 1.82 & 1.98 & 2.53 & $+0.25$ ($p < 10^{-6}$) \\
    Wan 3.0 & 2.62 & \textbf{3.53} & 1.83 & 1.71 & 2.48 & $+0.23$ ($p < 10^{-3}$) \\
    \textbf{ProxyEditor (Ours)} & \textbf{2.85} & 3.45 & \textbf{2.27} & \textbf{2.46} & \textbf{2.75} & -- \\
    \bottomrule
  \end{tabular}
\end{table}

Table~\ref{tab:robustness} confirms that every primary conclusion transfers cleanly to GPT-6.2-Sol.
Although GPT-6.2-Sol scores systematically stricter than Gemini-3.1-Pro, the two judges correlate closely across all evaluated clips (Spearman $\rho = 0.700$) and across the five system-level averages (Pearson $r = 0.996$).
ProxyEditor ranks first overall and on Temporal, Reasoning, and Reference, outperforming every baseline with high statistical significance ($p < 10^{-3}$ across all four paired comparisons, including all four tracks over identical-data No-Proxy LoRA).
These results confirm that ProxyEditor's gains are robust across distinct VLM judge families rather than an artifact of single-evaluator bias.

\subsection{User Study}
\label{app:human_eval}

To directly verify human perceptual preference beyond automated VLM judges, we conduct a blind side-by-side human preference study comparing ProxyEditor against the leading commercial editor Wan 3.0 on OmniEdit-Bench.

\paragraph{Protocol and Inter-Rater Reliability.}
We evaluate $N = 325$ OmniEdit-Bench clips across all four visual tracks (Table~\ref{tab:human_gsb}), with each comparison judged independently by three evaluators for 975 total pairwise judgments.
Evaluators view the source video, editing instruction, any reference image on Reference tasks, and two anonymized candidate videos side by side in randomized left-right order with synchronized looping playback, while model identities, automated scores, and 3D proxies remain hidden.
Judgments follow three criteria aligned with the OmniEdit-Bench rubric, namely instruction adherence, source preservation, and temporal realism, and clip-level outcomes are aggregated by strict majority vote with three-way splits counted as ties.
Inter-rater reliability reaches substantial agreement overall (Fleiss' $\kappa = 0.628$, Table~\ref{tab:human_gsb}).

\begin{table}[ht]
  \centering
  \caption{\textbf{Blind side-by-side human preference study (ProxyEditor vs.\ Wan 3.0 on OmniEdit-Bench).}
  Results report 3-rater strict majority Win/Tie/Loss rates, Net Margin ($\text{Win \%} - \text{Loss \%}$), and Fleiss' $\kappa$ across $N = 325$ clips (975 total judgments).}
  \label{tab:human_gsb}
  \small
  \setlength{\tabcolsep}{9pt}
  \begin{tabular}{@{}l c cccc c@{}}
    \toprule
    \textbf{Track} & $N$ & \textbf{Win \%} & \textbf{Tie \%} & \textbf{Loss \%} & \textbf{Net} & $\kappa$ \\
    \midrule
    Temporal & 119 & 30.3 & 63.9 & 5.9 & $+24.4$ & 0.602 \\
    Spatial & 89 & 18.0 & 69.7 & 12.4 & $+5.6$ & 0.646 \\
    Reference & 69 & 39.1 & 53.6 & 7.2 & $+31.9$ & 0.574 \\
    Reasoning & 48 & 47.9 & 39.6 & 12.5 & $+35.4$ & 0.644 \\
    \midrule
    \textbf{Overall (Majority)} & \textbf{325} & \textbf{31.4} & \textbf{59.7} & \textbf{8.9} & $\mathbf{+22.5}$ & \textbf{0.628} \\
    \textit{Pooled Votes (975)} & -- & 31.4 & 58.6 & 10.1 & $+21.3$ & -- \\
    \bottomrule
  \end{tabular}
\end{table}

\paragraph{Results and Alignment with Automated Judges.}
Table~\ref{tab:human_gsb} confirms a clear human preference for ProxyEditor over Wan 3.0: under 3-rater majority vote, evaluators prefer ProxyEditor on $31.4\%$ of clips versus $8.9\%$ for Wan 3.0, yielding a $+22.5\%$ net margin that stays consistent under pooled votes ($+21.3\%$) and full-benchmark track reweighting ($+20.8\%$).
ProxyEditor achieves statistically significant preference gains on unseen zero-shot Reasoning ($+35.4\%$), Reference ($+31.9\%$), and Temporal ($+24.4\%$, all $p < 0.003$), while matching Wan 3.0 with a slight $+5.6\%$ edge on Spatial.
This per-track ranking matches our automated Gemini-3.1-Pro margins, confirming that ProxyEditor's automated OmniEdit-Bench gains translate directly into perceptual improvements judged by human evaluators.

\subsection{Zero-Shot Evaluation on PhyCoVE}
\label{app:phycove}

To assess zero-shot generalization on physics-grounded video editing, we evaluate our frozen ProxyTemp-5K model on all 533 cases of PhyCoVE \citep{yue2026phycove}, spanning rigid-body, elastic, fluid, and multi-material interventions across simulated and real-world scenes.

\paragraph{Zero-Shot Protocol and Official Evaluator.}
Neither stage uses any PhyCoVE training data or task-specific prompt tuning, and our unmodified proxy compiler synthesizes each edit-local 3D proxy directly from the source video and editing instruction.
All outputs are scored with the official PhyCoVE suite: GPT-6 Astra rates \emph{Edit Adherence} (EA, 1--5), \emph{Physical Commonsense} (PC, 1--5), and \emph{Joint} pass rate ($\text{EA} \ge 4 \land \text{PC} \ge 4$), SAM 2 and CoTracker3 measure \emph{Counterfactual Fidelity} (CF) and \emph{Mask IoU}, and standard visual metrics report PSNR, SSIM, LPIPS, and FVD.

\begin{table*}[ht]
  \centering
  \caption{\textbf{Full nine-metric zero-shot evaluation on PhyCoVE.}
  Baseline rows, the \emph{No edit} reference, and Kendall $\tau$ correlations with human preference follow \citet{yue2026phycove}.
  Bold and underline mark the best and second-best scores.}
  \label{tab:phycove_full}
  \footnotesize
  \setlength{\tabcolsep}{0pt}
  \begin{tabular*}{\linewidth}{@{\extracolsep{\fill}}l ccccc cccc@{}}
    \toprule
    & \multicolumn{5}{c}{\textbf{Physical Metrics}} & \multicolumn{4}{c}{\textbf{Visual Fidelity}} \\
    \cmidrule(lr){2-6} \cmidrule(lr){7-10}
    \textbf{Method} & \textbf{Joint (\%) $\uparrow$} & \textbf{EA $\uparrow$} & \textbf{CF $\uparrow$} & \textbf{PC $\uparrow$} & \textbf{Mask IoU $\uparrow$} & \textbf{PSNR $\uparrow$} & \textbf{SSIM $\uparrow$} & \textbf{LPIPS $\downarrow$} & \textbf{FVD $\downarrow$} \\
    \midrule
    \multicolumn{10}{c}{\textit{Open-Source Editors \citep{yue2026phycove}}} \\
    OmniWeaving & 2.8 & 1.56 & $-0.182$ & 4.05 & 0.222 & 22.17 & 0.813 & 0.274 & 282 \\
    Kiwi-Edit & 6.0 & 1.86 & $-0.005$ & 4.03 & 0.325 & \underline{26.30} & \underline{0.860} & \underline{0.113} & 131 \\
    JoyAI & 7.7 & 1.86 & 0.100 & 4.15 & \underline{0.331} & 24.28 & 0.792 & 0.196 & 257 \\
    \midrule
    \multicolumn{10}{c}{\textit{Commercial Editors \citep{yue2026phycove}}} \\
    Kling 4.0 & 8.3 & 1.88 & 0.107 & 4.41 & \textbf{0.334} & 23.48 & 0.806 & 0.127 & 135 \\
    Wan 3.0 & 9.9 & 1.99 & 0.113 & 4.41 & 0.327 & 26.15 & 0.843 & 0.121 & 166 \\
    H3-Proprietary & 11.1 & \underline{2.20} & 0.134 & 4.39 & 0.306 & 23.44 & 0.785 & 0.155 & \underline{105} \\
    Seedance 2.5 & \underline{12.0} & 2.07 & 0.126 & 4.42 & 0.330 & \textbf{28.28} & \textbf{0.891} & \textbf{0.086} & \textbf{87} \\
    \midrule
    \multicolumn{10}{c}{\textit{Open-Weight Backbone (MiniMax-H3 INT8, Zero-Shot)}} \\
    H3-Open (INT8) & 8.6 & 1.91 & \underline{0.145} & \textbf{4.74} & 0.324 & 23.78 & 0.779 & 0.133 & 118 \\
    \textbf{ProxyEditor (Ours)} & \textbf{14.1} & \textbf{2.47} & \textbf{0.162} & \underline{4.54} & 0.291 & 23.64 & 0.771 & 0.172 & 132 \\
    \midrule
    \multicolumn{10}{c}{\textit{Reference \& Human-Preference Rank Correlation \citep{yue2026phycove}}} \\
    \textit{No edit (Reference)} & -- & -- & 0.000 & -- & 0.359 & 30.03 & 0.960 & 0.043 & 147 \\
    \textit{Kendall $\tau$ vs.\ Human} & 1.00 & 0.90 & 0.90 & 0.62 & 0.24 & 0.24 & 0.05 & 0.43 & 0.62 \\
    \bottomrule
  \end{tabular*}
\end{table*}

\paragraph{Results and Copy-Source Analysis.}
In Table~\ref{tab:phycove_full}, ProxyEditor ranks first overall on all three metrics most strongly aligned with human preference ($\tau = 0.90$--$1.00$), outperforming every open-source and commercial baseline by lifting H3-Open (INT8) from 8.6\% to 14.1\% Joint pass rate, 1.91 to 2.47 Edit Adherence, and 0.145 to 0.162 Counterfactual Fidelity.
Crucially, it cuts complete no-edit failures ($\text{EA} = 1$) nearly in half, from 58.5\% down to 31.3\%, while nearly doubling high-fidelity counterfactual trajectories ($\text{CF} \ge 0.5$, from 13.5\% to 23.1\%).
This gap also explains the copy-source bias noted by \citet{yue2026phycove} and Appendix~\ref{app:submetrics}: leaving the source video untouched achieves the highest Mask IoU, PSNR, SSIM, and LPIPS at zero counterfactual fidelity ($\tau = 0.05$--$0.43$), so H3-Open's high no-edit rate artificially inflates its standalone Physical Commonsense (4.74 vs.\ 4.54) and pixel-similarity scores.
Even while executing far more counterfactual edits, ProxyEditor still ranks second overall on Physical Commonsense (4.54), surpassing all four commercial editors (4.39--4.42).

\subsection{Zero-Shot Evaluation on CoVEBench}
\label{app:covebench}

To assess zero-shot generalization on multi-point compositional video editing, we evaluate our frozen ProxyTemp-5K model alongside five baseline editors on all 626 tasks of CoVEBench \citep{wu2026covebench} (Table~\ref{tab:external}).

\paragraph{Zero-Shot Protocol and Official Evaluator.}
Neither stage uses any CoVEBench training data or task-specific prompt tuning, and our unmodified proxy compiler synthesizes each edit-local 3D proxy directly from the source video and editing instruction.
All outputs are scored with the official CoVEBench Qwen3.5-122B-A10B checklist evaluator on a 0--100 scale across four subjective metrics: \emph{Union Accuracy} (UAS, requiring all execution-accuracy and physical-logic items in a task to pass jointly), \emph{Instruction Following Score} (IFS), \emph{Video Realism Score} (VRS), and \emph{Semantic Consistency} (SEM).

\paragraph{Semantic Fidelity Trade-Off.}
Mirroring our OmniEdit-Bench Preservation (Appendix~\ref{app:submetrics}) and PhyCoVE Physical Commonsense (Appendix~\ref{app:phycove}) analyses, H3-Open (INT8) and Seedance 2.5 score highest on standalone SEM (95.05 and 94.66) yet lowest on UAS (63.48 and 62.00) because conservative under-editing leaves source semantics mostly unchanged.
By contrast, ProxyEditor executes far more multi-point compositional edits, lifting UAS by $+11.3$ over H3-Open (INT8) to 74.77 while maintaining strong semantic fidelity (91.83 SEM).
Together with the PhyCoVE results, these findings confirm that training a single ProxyTemp-5K adapter to render edit-local 3D proxies transfers robustly to both physical counterfactual and multi-point compositional editing without benchmark-specific tuning.

\end{document}